\documentclass{article}

\usepackage[T1]{fontenc}
\usepackage[utf8]{inputenc}
\usepackage{microtype}
\usepackage{graphicx}
\usepackage{booktabs}
\usepackage{multirow}
\usepackage{xcolor}
\usepackage{colortbl}
\usepackage{xspace}
\usepackage{xurl}
\usepackage{placeins}

\definecolor{evoBlue}{HTML}{1D4ED8}
\definecolor{evoOrange}{HTML}{C2410C}
\definecolor{evoMuted}{HTML}{64748B}
\definecolor{evoRow}{HTML}{EFF6FF}
\definecolor{evoGroup}{HTML}{F1F5F9}
\usepackage{hyperref}

\usepackage[preprint]{icml2027}

\usepackage{amsmath}
\usepackage{amssymb}
\usepackage{mathtools}
\usepackage{amsthm}

\theoremstyle{plain}
\newtheorem{theorem}{Theorem}[section]
\newtheorem{proposition}[theorem]{Proposition}

\newcommand{\sys}{\textsc{EvoCost}\xspace}
\newcommand{\harness}{\mathcal{H}}
\newcommand{\utility}{\mathcal{U}}
\newcommand{\cost}{\mathcal{C}}
\newcommand{\closure}{\mathcal{K}}
\newcommand{\rangesep}{\ensuremath{\sim}}

\hypersetup{pdftitle={EvoCost: Cost-Effective Agents via Harness Self-Evolution},
  pdfauthor={Meihao Fan, Yuxin Zhang, Ju Fan, Shaolei Zhang, Jie Song, Peng Li, Tieying Zhang, Jianjun Chen, Wu Xiang, Xiaoyong Du},
  pdfsubject={Preprint}}

\icmltitlerunning{EvoCost: Cost-Effective Agents via Harness Self-Evolution}
\begin{document}

\twocolumn[
  \icmltitle{EvoCost: Cost-Effective Agents via Harness Self-Evolution}

  \icmlsetsymbol{equal}{*}

  \begin{icmlauthorlist}
    \icmlauthor{Meihao Fan}{ruc}
    \icmlauthor{Yuxin Zhang}{ruc}
    \icmlauthor{Ju Fan}{ruc}
    \icmlauthor{Shaolei Zhang}{ruc}
    \icmlauthor{Jie Song}{bdus}
    \icmlauthor{Peng Li}{bdus}
    \icmlauthor{Tieying Zhang}{bdus}
    \icmlauthor{Jianjun Chen}{bdus}
    \icmlauthor{Wu Xiang}{bdcn}
    \icmlauthor{Xiaoyong Du}{ruc}
  \end{icmlauthorlist}

  \icmlaffiliation{ruc}{Renmin University of China, China}
  \icmlaffiliation{bdus}{ByteDance Inc., USA}
  \icmlaffiliation{bdcn}{ByteDance Inc., China}
  \icmlcorrespondingauthor{Ju Fan}{fanj@ruc.edu.cn}

  \icmlkeywords{LLM Agents, Harness Self-Evolution, Cost-Effective Inference, Constrained Optimization, Support DAG}

  \vskip 0.18in
]

\printAffiliationsAndNotice{}

\begin{abstract}
LLM agents can incur substantial inference cost on complex tasks that require long interaction trajectories. Existing cost-saving methods mainly compress accumulated history or control execution stopping, but do not change the behavior that generates unnecessary interactions. We introduce \sys, a framework for \emph{cost-effective harness self-evolution} that learns from execution experience to reduce unnecessary interactions in future executions while preserving task performance. \sys first performs \emph{cost-saving opportunity discovery} by reconstructing execution dependencies and combining them with execution outcomes to identify interactions that can be safely skipped, collapsed, batched, or redirected. It then performs \emph{validated harness evolution}, translating these opportunities into reusable harness edits and retaining updates that reduce inference cost while meeting stage-dependent task-performance requirements. Across four benchmarks and three model backbones, \sys reduces inference cost relative to the original harness in all 12 settings by 22.7\% on average, while improving or preserving task performance in 10 of them. These results demonstrate that harness self-evolution can provide a practical path toward more cost-effective agent execution.
\end{abstract}

\section{Introduction}
\label{sec:introduction}

LLM agents solve increasingly complex tasks through repeated reasoning, tool use, and environment interaction, yet incur steep inference cost~\citep{yao2023react,yang2024sweagent,wang2024codeact}---especially on long-horizon engineering workflows spanning dozens of rounds~\citep{huang2026deepswe}. In a 2026 Stack Overflow survey, 38\% of developers cited cost as a primary barrier to adopting AI agents~\citep{stackoverflow2026agents}. This raises a central optimization question for practical deployment: \emph{how can we substantially reduce agent inference cost while preserving or improving task performance under fixed model weights?}

\begin{figure}[!t]
\centering
\includegraphics[width=\linewidth]{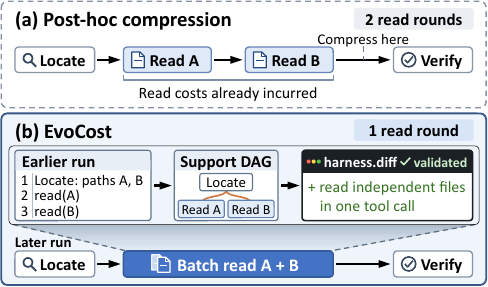}
\caption{\textbf{Proactive harness evolution prevents avoidable interactions upfront rather than compressing traces post hoc.} Instead of compressing after redundant reads are paid for, \sys uses trace dependencies to learn and validate reusable edits that batch independent reads in future runs.}
\label{fig:motivation}
\end{figure}

Existing cost-reduction methods intervene mainly \emph{after} interactions occur, either compressing accumulated history~\citep{xiao2026trajectoryreduction,pan2026zipact,ren2026taco} or stopping low-yield loops early~\citep{guo2026eet}. While lowering downstream prompt length, they cannot recover tokens already spent on redundant turns; aggressive compression also risks discarding needed evidence~\citep{pan2026zipact}, and rewriting prior context breaks exact-prefix KV caches~\citep{zheng2024sglang}. More fundamentally, reshaping agent behavior prevents avoidable interactions.

An agent's policy depends not only on model weights, but also on its \emph{harness}---reusable instructions, procedural skills, tool interfaces, and executor code~\citep{wang2024voyager,yang2024sweagent,lee2026metaharness}. \emph{Harness evolution} iteratively improves an agent by proposing, validating, and retaining reusable edits from execution traces and outcome feedback~\citep{khattab2024dspy,hu2025adas,zhang2025aflow,agrawal2026gepa,lee2026metaharness,xu2026lifeharness}. Unlike post-hoc trace compression, it modifies future control flow before unnecessary costs arise (Figure~\ref{fig:motivation}). Yet prior harness and workflow optimizers focus almost exclusively on accuracy, overlooking inference cost.

\begin{figure}[!t]
\centering
\includegraphics[width=0.96\linewidth]{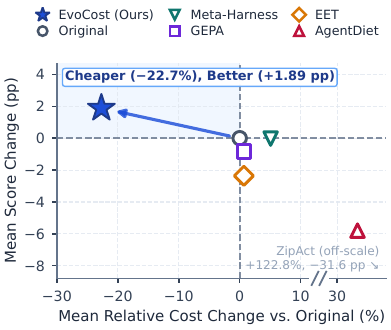}
\caption{\textbf{\sys is the only method in the cheaper-and-better region across all 12 settings.} Relative to Original, \sys cuts mean cost by 22.7\% while gaining +1.89 score points.}
\label{fig:page1_pareto}
\end{figure}

\paragraph{Our Proposal.}
Optimizing a harness for cost differs from optimizing it for task performance. It requires identifying which interactions can be safely avoided and translating these opportunities into reusable harness edits. We propose \sys for cost-effective harness self-evolution.\footnote{Source code will be released upon publication.}

The first step is \emph{cost-saving opportunity discovery}. Rather than relying on local cost signals alone, \sys reasons about execution dependencies to distinguish costly interactions from those necessary for downstream decisions. Specifically, \sys builds a support directed acyclic graph (DAG) from traces to capture how outputs support later decisions, combining dependencies with outcomes to spot steps to skip, collapse, batch, or redirect.

The second step is \emph{validated harness evolution}. Individually promising harness edits may interact or lose their benefits when combined, so \sys validates edits at both the individual and composed levels. \sys uses Parallel Patch Generation to produce independent harness edits from the same harness snapshot, and then employs a merging agent to reconcile compatible edits across harness components. \sys further applies Hybrid Gating to filter unsupported edits and compare the merged harness against the current one under stage-dependent cost and task-performance thresholds. Only validated updates are retained, and the resulting execution trajectories initiate the next round of discovery, closing the self-evolution loop.

The contributions can be summarized as below:
\begin{itemize}
\item We introduce \emph{cost-effective harness self-evolution} as a new approach to agent cost reduction, shifting optimization from post-hoc trace reduction to proactive improvement of future agent behavior.
\item We propose \sys, which combines \emph{cost-saving opportunity discovery} with \emph{validated harness evolution} to identify safely avoidable interactions and convert them into reusable harness edits.
\item We evaluate \sys across four benchmarks and three backbones, reducing inference cost in all 12 settings by 22.7\% on average while preserving or improving task performance in 10 (Figure~\ref{fig:page1_pareto}).
\end{itemize}

\begin{figure*}[!t]
\centering
\includegraphics[width=1.00\linewidth]{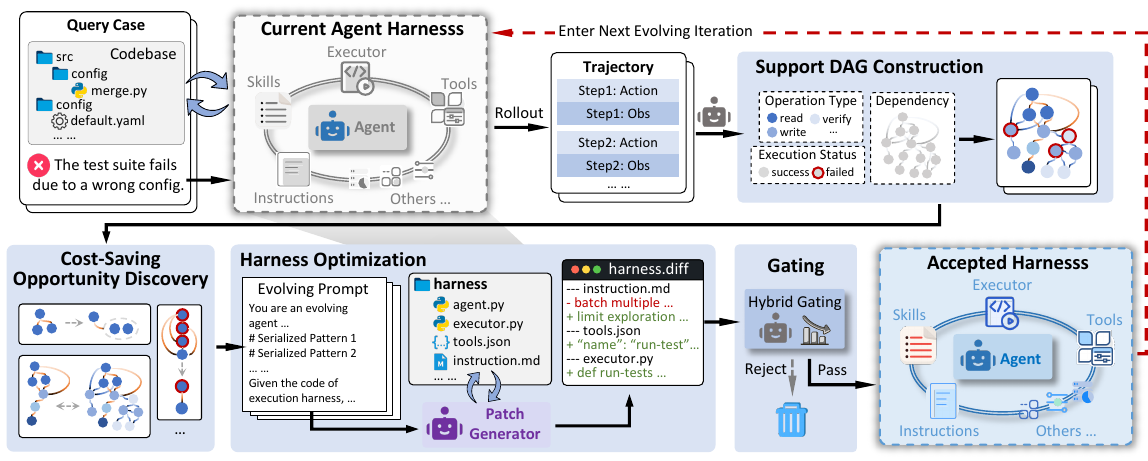}
\caption{\textbf{Overview of the \sys self-evolution loop.} Each cycle rolls out the current harness, builds a support DAG to extract four cost-saving patterns, and applies parallel patch generation, merging, and Hybrid Gating to retain validated updates.}
\label{fig_overview}
\end{figure*}

\section{Problem Formulation}
\label{sec:preliminaries}
\label{sec:problem_formulation}

An LLM agent pairs a fixed language model $f_\theta$ with an executable \emph{harness} $\harness=(I,S,\Omega,E)$ governing behavioral instructions $I$, procedural skills $S$, tool interfaces $\Omega$, and executor code $E$~\citep{yao2023react,yang2024sweagent}. At each step $t$, the harness constructs model inputs, executes tool actions, and determines termination.

On task $x$, running $\harness$ yields trajectory $\tau(x;\harness)=((a_t,o_t))_{t=1}^{T}$ of actions $a_t$ (including tool calls) and observations $o_t$. \emph{Harness evolution} updates $\harness \mapsto \harness'$ between executions from prior trajectories and outcome feedback while holding $f_\theta$ fixed, improving future execution via reusable harness changes rather than weight updates.

Let $\utility(\tau,x)$ be the benchmark-verified task score. Inference cost sums across primary and auxiliary calls over uncached-input, cached-input, and output tokens:
\begin{equation}
\cost(\tau)=\sum_{t=1}^{T}
\left(p_{\mathrm{u}}n_t^{\mathrm{u}}+p_{\mathrm{c}}n_t^{\mathrm{c}}+p_{\mathrm{o}}n_t^{\mathrm{o}}\right),
\label{eq:trajectory_cost}
\end{equation}
where $n_t^q$ and $p_q$ are the token count and unit price for $q \in \{\mathrm{u},\mathrm{c},\mathrm{o}\}$. Separating cached and uncached inputs is essential because rewriting history breaks exact-prefix caching and can raise dollar cost~\citep{zheng2024sglang}.

Over deployment task distribution $\mathcal{D}$, we seek a harness solving the constrained cost-minimization problem
\begin{equation}
\begin{gathered}
\min_{\harness}\ \mathbb{E}_{x\sim\mathcal{D}}[\cost(\tau(x;\harness))]
\\ \text{s.t.}\quad
\mathbb{E}_{x\sim\mathcal{D}}[\utility(\tau(x;\harness),x)]\ge U_{\min},
\end{gathered}
\label{eq:harness_optimization}
\end{equation}
where $U_{\min}$ is the minimum acceptable expected score. Unlike post-hoc compression, Eq.~\eqref{eq:harness_optimization} optimizes future trajectories directly. We estimate expectations on a finite reserved development set~\citep{dwork2015adaptive} and evaluate generalization on strictly held-out benchmarks.

\section{The \sys Framework}
\label{sec:method_overview}

To solve Eq.~\eqref{eq:harness_optimization}, \sys alternates cost-saving opportunity discovery and validated harness evolution (Figure~\ref{fig_overview}, Algorithm~\ref{alg:evocost}). Each cycle reconstructs execution dependencies to locate avoidable work while preserving downstream evidence, merges coherent edits from one snapshot, and applies Hybrid Gating to keep updates passing both gates.

\subsection{Cost-Saving Opportunity Discovery}
\label{sec:pattern_discovery}

Cutting inference cost without hurting accuracy requires separating avoidable work from steps that support completion. Because agents adapt dynamically to environment feedback, temporal order and step token counts cannot reveal which outputs matter downstream; \sys therefore reconstructs explicit execution dependencies.

\begin{algorithm}[!t]
\caption{\sys: Harness Self-Evolution}
\label{alg:evocost}
\begin{algorithmic}[1]
\STATE \textbf{Input:} $\harness^{(0)}$, $\mathcal{V}$, $K_{\max}$, thresholds $\{(\eta_r, p_r, \gamma_r)\}_{r=1}^{R_{\max}}$
\STATE Set $r \leftarrow 1$; roll out $\harness^{(0)}$ on $\mathcal{V}$ to obtain traces $\mathcal{T}^{(0)}$
\FOR{$k = 0, \dots, K_{\max}-1$}
  \STATE Build DAGs $G_\tau$ and closures $\closure(\tau)$ for $\tau \in \mathcal{T}^{(k)}$
  \STATE Group patterns into evidence batches $\{\mathcal{P}_j\}_{j=1}^{M_k}$
  \STATE \textbf{parallel for} $j=1,\dots,M_k$: $\Delta_j \leftarrow A_{\mathrm{evo}}(\harness^{(k)}, \mathcal{P}_j)$
  \STATE Screen patches (syntax + judge $\ge \eta_r$) $\rightarrow \mathcal{J}$
  \IF{$\mathcal{J} = \emptyset$}
    \STATE $\harness^{(k+1)} \leftarrow \harness^{(k)}$; \textbf{continue}
  \ENDIF
  \STATE $\widetilde{\harness} \leftarrow \harness^{(k)} \oplus A_{\mathrm{merge}}(\harness^{(k)}, \{(\Delta_j, \mathcal{P}_j)\}_{j\in\mathcal{J}})$
  \STATE Paired validation of $\widetilde{\harness}$ vs. $\harness^{(k)}$ on $\mathcal{V}$ $\rightarrow (\widehat{\utility}, \widehat{\cost}, \mathcal{O})$
  \IF{Eq.~\eqref{eq:main_gate} holds at stage $r$}
    \STATE $\harness^{(k+1)} \leftarrow \widetilde{\harness}$; update $\mathcal{T}^{(k+1)}$
    \STATE $r \leftarrow \min(r+1, R_{\max})$
    \IF{accepted at $R_{\max}$} \STATE \textbf{break} \ENDIF
  \ELSE
    \STATE $\harness^{(k+1)} \leftarrow \harness^{(k)}$; $\mathcal{T}^{(k+1)} \leftarrow \mathcal{T}^{(k)}$
  \ENDIF
\ENDFOR
\STATE \textbf{Return:} Evolved harness $\harness^{*}$
\end{algorithmic}
\end{algorithm}

\paragraph{Support DAG Construction.}
\sys annotates each step $v_t$ with operation type, status, touched resources, and outcome signature. Given only the task and model-visible trajectory prefix, an LLM annotator adds edge $(v_s, v_t)$ whenever information or an artifact from $v_s$ is directly used at $v_t$ (full schema and rules in Appendix~\ref{app:method_details}).

For answer-submission or terminal-validation nodes $\mathcal{V}_{\mathrm{term}}$, the dependency closure is
\begin{equation}
\closure(\tau)=\mathcal{V}_{\mathrm{term}}\cup
\operatorname{Anc}_{G_\tau}(\mathcal{V}_{\mathrm{term}}),
\label{eq:dependency_closure}
\end{equation}
where $\operatorname{Anc}_{G_\tau}(\cdot)$ returns all ancestors in $G_\tau$. Round cost spots expensive steps, whereas $\closure(\tau)$ marks outputs supporting terminal decisions. Steps inside $\closure(\tau)$ can still incur redundant round trips, so edits preserve required outputs while narrowing or combining calls.

\begin{figure*}[!t]
\centering
\includegraphics[width=1.00\linewidth]{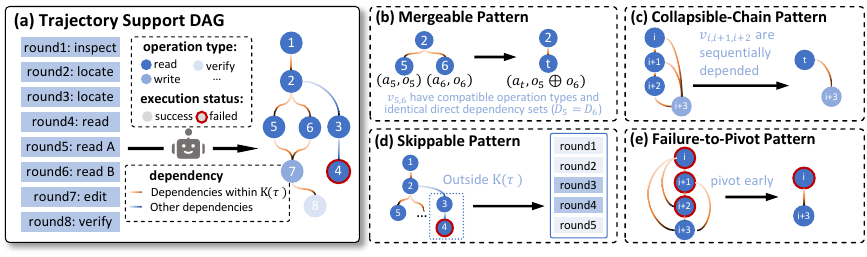}
\caption{\textbf{Support DAG structure and execution outcomes expose four actionable cost-saving intervention patterns.} Dependency closure and predecessor structure distinguish skippable, collapsible, mergeable, and failure-to-pivot segments beyond local token counts.}
\label{fig:pattern_discovery}
\end{figure*}

\paragraph{Intervention-Oriented Patterns.}
Figure~\ref{fig:pattern_discovery} shows four intervention patterns from $G_\tau$ and execution outcomes:
\emph{Skippable} segments are maximal contiguous sequences of $\ge 2$ steps outside $\closure(\tau)$, suggesting reusable skipping conditions.
\emph{Collapsible} paths are successful serial chains inside $\closure(\tau)$ whose intermediate outputs are consumed only along that path, enabling a bounded composite tool.
\emph{Mergeable} groups contain 2--4 successful steps with identical direct predecessors and no mutual dependence; with compatible outputs and disjoint write resources, they can be batched into one call.
\emph{Failure-to-Pivot} segments capture consecutive failures followed by recovery, motivating earlier redirection when stalled.
Collapsible, Mergeable, and Failure-to-Pivot cut rounds while preserving accuracy; Skippable adds a cost--accuracy lever governed by Hybrid Gating.

For example, in Figure~\ref{fig:pattern_discovery}(b), reading files A and B shares a predecessor without mutual dependence, allowing a batched read, whereas a read discovering the next path induces a serial dependency batching must respect. Similarly, Failure-to-Pivot retains failed attempts and recovery context to flag stalled strategies without a rigid global retry cap. To promote generalization, \sys groups recurring instances across reserved tasks into evidence batches preserving actions, dependencies, and outcomes.

\subsection{Patch Generation and Merging}
\label{sec:harness_evolution}

Validated harness evolution turns grouped opportunities into coordinated edits across $(I,S,\Omega,E)$---for instance, batching file reads pairs a usage instruction with a matching tool schema and combined-result executor. Each proposal turns an observed pattern into a reusable rule rather than hardcoding instance paths.

Sequential editing makes later edits depend on earlier ones and accumulates redundant rules, while independent edits can conflict. \sys decouples proposal generation from integration: generators produce isolated diffs $\Delta_j$ against the same snapshot $\harness$, and after screening retains index set $\mathcal{J}$, a merger reconciles compatible edits:
\begin{equation}
\begin{gathered}
\Delta_j=A_{\mathrm{evo}}(\harness,\mathcal{P}_j),\\
\widetilde{\harness}=\harness\oplus
A_{\mathrm{merge}}\!\left(\harness,\{(\Delta_j,\mathcal{P}_j)\}_{j\in\mathcal{J}}\right),
\end{gathered}
\label{eq:main_patch}
\end{equation}
where $\oplus$ applies the merged diff. Generators never mutate the shared snapshot, and each proposal remains linked to its motivating evidence. The merger resolves overlapping edits, enforces cross-component consistency across $(I,S,\Omega,E)$, prunes duplicate rules to control recurring prompt overhead (Figure~\ref{fig:parallel_evolution}, Appendix~\ref{app:sec:harness_evolution}), and retains a compatible subset whenever full reconciliation fails.

\subsection{Validation and Staged Gating}
\label{sec:hybrid_gating}

Structural compatibility alone does not guarantee savings or generalization, yet rolling out every individual proposal is costly and misses joint effects. Hybrid Gating decouples cheap pre-merge screening from paired rollout validation.

\paragraph{Patch-Level Screening.}
Deterministic checks reject diffs that fail to apply or parse. An LLM judge~\citep{zheng2023judge} scores surviving diffs against source evidence $\mathcal{P}_j$, filtering task-specific or weakly supported edits and weighing expected savings against permanent prompt/schema overhead; patches meeting threshold $\eta_r$ advance to merging.

\paragraph{Iteration-Level Validation.}
Candidate $\harness_1$ and current harness $\harness_0$ run on identical validation tasks under matched model, environment, and resource limits. Mean score $\widehat{\utility}$ covers all validation tasks (zero-scoring errors or missing runs), while mean cost $\widehat{\cost}$ uses their common error-free subset $\mathcal{O}$ so infrastructure failures cannot mimic savings. At stage $r$, acceptance requires
\begin{equation}
\begin{gathered}
|\mathcal{O}|>0,\\
\widehat{\utility}(\harness_1)\ge p_r\widehat{\utility}(\harness_0),\\
\frac{\widehat{\cost}(\harness_1)-\widehat{\cost}(\harness_0)}
{\widehat{\cost}(\harness_0)}\le\gamma_r,
\end{gathered}
\label{eq:main_gate}
\end{equation}
where $p_r\in(0,1]$ is the score-retention floor and $\gamma_r<0$ is the relative cost-change cap, tightened monotonically across stages ($p_1\le\cdots\le p_{R_{\max}}$, $\gamma_1\ge\cdots\ge\gamma_{R_{\max}}$). Rejected candidates leave $\harness$ and stage unchanged; accepted updates advance the stage and supply next-cycle trajectories until final-stage acceptance or budget $K_{\max}$.

\begin{proposition}[Staged Cost--Utility Progression]
\label{prop:hybrid_gating}
Suppose Hybrid Gating runs with monotonic thresholds $p_r \in (0,1]$ and $\gamma_r \in (-1, 0)$ over a fixed validation set $\mathcal{V}$, with $m \ge 1$ accepted updates and common error-free sets $\mathcal{O}^{(k)} = \mathcal{V}$ at each accepted cycle. Then $\harness^{(m)}$ satisfies
\begin{equation}
\begin{gathered}
\widehat{\cost}(\harness^{(m)}) \le \widehat{\cost}(\harness^{(0)}) \prod_{r=1}^{m}(1+\gamma_r), \\
\widehat{\utility}(\harness^{(m)}) \ge \widehat{\utility}(\harness^{(0)}) \prod_{r=1}^{m} p_r.
\end{gathered}
\label{eq:prop_bounds}
\end{equation}
Moreover, requiring $|\mathcal{O}^{(k)}|>0$ and zero-scoring failures prevents errors from causing spurious savings.
\end{proposition}
\noindent\textit{Proof sketch.} Rejected cycles leave $\harness$ and $r$ unchanged; each accepted update advances $r$, multiplying paired cost by $\le 1+\gamma_r < 1$ and retaining score by $\ge p_r$. Telescoping over $m$ accepted cycles yields~\eqref{eq:prop_bounds} (Appendix~\ref{app:proof_prop1}).

\section{Experiments}
\label{sec:experiments}

\subsection{Experimental Setup}
\label{sec:experimental_setup}

\paragraph{Benchmarks.}
We evaluate four agent benchmarks via Harbor~\citep{harbor2026framework}, reserving 16 development tasks each for discovery and validation while keeping all remaining tasks strictly held out: SWE-bench Verified (484 held-out) for repository issue resolution~\citep{jimenez2024swebench}, DeepSWE v1 (97 held-out) for long-horizon engineering across 91 repositories and five languages~\citep{huang2026deepswe}, Data Agent Benchmark (DAB, 88 held-out) for heterogeneous data systems with hidden validators~\citep{ma2026dab}, and Terminal-Bench 2.1 (73 held-out) for containerized workflows across software engineering, sysadmin, and data science~\citep{merrill2026terminalbench,terminalbench2026release21}. Together they span code editing, data access, and stateful terminal execution with executable verifiers.

\begin{table*}[!t]
\centering
\caption{\textbf{\sys cuts inference cost in all 12 benchmark--backbone settings (22.7\% mean reduction) while improving or preserving task performance in 10.} Scores are percentages and costs are in \$/task. The second \sys row shows changes vs.\ Original (blue: improvement; orange: deterioration); best per column is \textbf{bold} and second-best is \underline{underlined}.}
\label{tab:main_results}
\vskip 0.05in
\small
\setlength{\tabcolsep}{3pt}
\renewcommand{\arraystretch}{0.98}
\resizebox{0.9\linewidth}{!}{
\begin{tabular}{l*{8}{r}}
\toprule
Method & \multicolumn{2}{c}{SWE-bench} & \multicolumn{2}{c}{DeepSWE v1}
& \multicolumn{2}{c}{DAB} & \multicolumn{2}{c}{Terminal-Bench 2.1} \\
\cmidrule(lr){2-3}\cmidrule(lr){4-5}\cmidrule(lr){6-7}\cmidrule(lr){8-9}
& Resolved $\uparrow$ & Cost $\downarrow$ & Resolved $\uparrow$ & Cost $\downarrow$ & Accuracy $\uparrow$ & Cost $\downarrow$ & Pass $\uparrow$ & Cost $\downarrow$ \\
\midrule
\rowcolor{evoGroup}
\multicolumn{9}{c}{\textbf{(a) DeepSeek-V4-Flash}} \\
Original & 68.18 & 0.0391 & \textbf{11.34} & 0.2963 & \textbf{53.41} & 0.0224 & 49.32 & 0.0478 \\
AgentDiet & 64.05 & 0.0453 & 0.00 & 0.3714 & 38.64 & 0.0498 & 47.95 & 0.0517 \\
EET & 67.77 & \underline{0.0355} & 0.00 & 0.5024 & 50.00 & 0.0195 & 50.68 & 0.0501 \\
ZipAct & 6.20 & 0.0529 & 0.00 & 0.4024 & 1.14 & 0.0303 & 4.11 & 0.0648 \\
GEPA & 71.69 & 0.0414 & \underline{5.15} & \underline{0.2305} & 50.00 & 0.0214 & 52.05 & \underline{0.0471} \\
Meta-Harness & \underline{72.93} & 0.0464 & \underline{5.15} & 0.2726 & 48.86 & \underline{0.0192} & \underline{53.42} & 0.0533 \\
\rowcolor{evoRow}
\sys & \textbf{74.38} & \textbf{0.0347} & \textbf{11.34} & \textbf{0.1306} & \underline{52.27} & \textbf{0.0173} & \textbf{56.16} & \textbf{0.0467} \\
{\scriptsize vs. Original} & {\scriptsize\textcolor{evoBlue}{$+6.20$}} & {\scriptsize\textcolor{evoBlue}{$-11.31\%$}} & {\scriptsize\textcolor{evoMuted}{$+0.00$}} & {\scriptsize\textcolor{evoBlue}{$-55.91\%$}} & {\scriptsize\textcolor{evoOrange}{$-1.14$}} & {\scriptsize\textcolor{evoBlue}{$-23.14\%$}} & {\scriptsize\textcolor{evoBlue}{$+6.85$}} & {\scriptsize\textcolor{evoBlue}{$-2.40\%$}} \\
\midrule
\rowcolor{evoGroup}
\multicolumn{9}{c}{\textbf{(b) GPT-5.6-Terra}} \\
Original & \textbf{76.65} & 0.3479 & \underline{30.93} & 1.0210 & 45.45 & 0.2243 & 64.38 & \underline{0.3272} \\
AgentDiet & 71.28 & 0.5298 & 20.62 & 1.4360 & 40.91 & 0.3713 & 60.27 & 0.4601 \\
EET & 68.60 & 0.2198 & 22.68 & \underline{0.6365} & \textbf{50.00} & 0.2126 & 65.75 & 0.4031 \\
ZipAct & 61.16 & 0.7186 & 0.00 & 1.5058 & 31.82 & 0.8723 & 45.21 & 0.6479 \\
GEPA & 71.07 & 0.2107 & 19.59 & 0.7526 & 45.45 & \underline{0.1896} & \textbf{68.49} & 0.4870 \\
Meta-Harness & 69.42 & \textbf{0.1848} & 26.80 & 0.9906 & \underline{47.73} & 0.2104 & \underline{67.12} & 0.4979 \\
\rowcolor{evoRow}
\sys & \underline{72.93} & \underline{0.1950} & \textbf{31.96} & \textbf{0.6042} & 45.45 & \textbf{0.1695} & \underline{67.12} & \textbf{0.2613} \\
{\scriptsize vs. Original} & {\scriptsize\textcolor{evoOrange}{$-3.72$}} & {\scriptsize\textcolor{evoBlue}{$-43.93\%$}} & {\scriptsize\textcolor{evoBlue}{$+1.03$}} & {\scriptsize\textcolor{evoBlue}{$-40.82\%$}} & {\scriptsize\textcolor{evoMuted}{$+0.00$}} & {\scriptsize\textcolor{evoBlue}{$-24.45\%$}} & {\scriptsize\textcolor{evoBlue}{$+2.74$}} & {\scriptsize\textcolor{evoBlue}{$-20.16\%$}} \\
\midrule
\rowcolor{evoGroup}
\multicolumn{9}{c}{\textbf{(c) GPT-5.5}} \\
Original & 70.45 & 1.2708 & 47.42 & 6.4541 & \underline{63.64} & \underline{1.1426} & 65.75 & 0.9993 \\
AgentDiet & 65.70 & 1.3974 & 37.11 & 5.8077 & \underline{63.64} & 1.5991 & \underline{67.12} & \underline{0.8966} \\
EET & 60.95 & \underline{1.0872} & 46.39 & 6.9893 & \textbf{65.91} & 1.2190 & \textbf{69.86} & 1.1219 \\
ZipAct & 43.80 & 6.8372 & 5.15 & \textbf{2.3463} & 25.00 & 5.9259 & 43.84 & 0.9765 \\
GEPA & \underline{75.62} & 1.4602 & \textbf{49.48} & 8.8095 & 62.50 & 1.1854 & 65.75 & 1.0786 \\
Meta-Harness & 74.38 & 1.3626 & \underline{48.45} & 7.0791 & 62.50 & 1.2601 & \textbf{69.86} & 1.2949 \\
\rowcolor{evoRow}
\sys & \textbf{76.03} & \textbf{1.0663} & \underline{48.45} & \underline{5.6965} & \underline{63.64} & \textbf{1.0466} & \textbf{69.86} & \textbf{0.8597} \\
{\scriptsize vs. Original} & {\scriptsize\textcolor{evoBlue}{$+5.58$}} & {\scriptsize\textcolor{evoBlue}{$-16.09\%$}} & {\scriptsize\textcolor{evoBlue}{$+1.03$}} & {\scriptsize\textcolor{evoBlue}{$-11.74\%$}} & {\scriptsize\textcolor{evoMuted}{$+0.00$}} & {\scriptsize\textcolor{evoBlue}{$-8.40\%$}} & {\scriptsize\textcolor{evoBlue}{$+4.11$}} & {\scriptsize\textcolor{evoBlue}{$-13.97\%$}} \\
\bottomrule
\end{tabular}}
\end{table*}

\paragraph{Baselines.}
We compare \sys against Original (unmodified \texttt{mini-swe-agent}~\citep{mini2025sweagent}), three runtime baselines---AgentDiet (reflection-based trajectory pruning~\citep{xiao2026trajectoryreduction}), ZipAct (compact state instead of full history~\citep{pan2026zipact}), and EET (experience-driven early termination~\citep{guo2026eet}), all in Harbor-compatible implementations---and two cost-adapted harness-evolution baselines: GEPA (reflective Pareto mutation~\citep{agrawal2026gepa}) and Meta-Harness (proposals conditioned on code, scores, and traces~\citep{lee2026metaharness}). We adapt both evolutionary baselines for joint cost--accuracy optimization, fixing external conditions (initial harness, 16 reserved tasks, editable artifacts, and cycle limits) while keeping each method's native proposal, selection, and acceptance rules (Appendix~\ref{app:baseline_details}).

\paragraph{Models and Metrics.}
Main experiments use DeepSeek-V4-Flash~\citep{deepseek2026v4}, GPT-5.6-Terra~\citep{openai2026terra}, and GPT-5.5~\citep{openai2026gpt55} (\texttt{DeepSeek-V4-Flash}, \texttt{gpt-5.6-terra}, \texttt{gpt-5.5-2026-04-24}). Within each comparison, model version, reasoning, token, sampling, and environment settings stay fixed, and the same backbone runs execution, DAG annotation, patch generation, merging, and judging (Appendix~\ref{app:prompt_structures}). Performance is measured by resolved rate (SWE-bench, DeepSWE), validator accuracy (DAB), and pass rate (Terminal-Bench 2.1). Cost is mean API spend per held-out task (\$/task) over all rollout calls via Eq.~\eqref{eq:trajectory_cost} under official uncached, cached, and output pricing (Appendix~\ref{app:api_pricing}); failed tasks remain in the score denominator and their calls count toward cost.

\subsection{Overall Comparison}
\label{sec:main_results}

\paragraph{Task Performance.}
Table~\ref{tab:main_results} compares \sys against Original and five baselines across all 12 benchmark--backbone settings. \sys achieves the top score in six of 12 settings (four strict wins, two ties) and preserves or improves upon Original in 10, raising mean score by 1.89 points. Against cost-adapted Meta-Harness, \sys lowers cost in 11 of 12 settings while matching or beating its score in 11. On DeepSeek-V4-Flash, \sys reaches 74.38\% on SWE-bench (+1.45 points over Meta-Harness) and 56.16\% on Terminal-Bench 2.1 (+2.74). On frontier backbones, it leads SWE-bench with GPT-5.5 (76.03\% vs.\ GEPA's 75.62\%) and DeepSWE with GPT-5.6-Terra (31.96\%). By contrast, runtime compressors (ZipAct, AgentDiet) often suffer sharp accuracy drops or higher cost from prefix-cache breaks and auxiliary calls.

\paragraph{Inference Cost and Search Amortization.}
Across all 12 settings, \sys consistently lowers mean rollout cost relative to Original and achieves the lowest cost among all compared methods in 10, with unweighted mean and median relative reductions of 22.69\% and 18.12\%. The largest saving occurs on DeepSWE with DeepSeek-V4-Flash ($-55.91\%$ cost at identical resolved rate). With GPT-5.5 on SWE-bench, \sys cuts cost by 16.09\% while raising resolved rate by 5.58 points; with GPT-5.6-Terra on DeepSWE, it lowers cost by 40.82\% while achieving the top score. GPT-5.6-Terra cost decomposition (Appendix~\ref{app:deployment_cost_decomposition}) shows spend drops far faster than calls across all benchmarks ($-43.9\%$ vs.\ $-14.8\%$ SWE-bench; $-40.8\%$ vs.\ $-11.1\%$ DeepSWE; $-24.4\%$ vs.\ $-6.3\%$ DAB; $-20.2\%$ vs.\ $-0.9\%$ TB-2.1), led by lower uncached-input charges per call. On a representative SWE-bench task (\texttt{sphinx-7757}, Appendix~\ref{app:sphinx_case}), \sys bounds repo queries, batches edits, and skips missing-dependency runs while solving the issue. Including search and rejected rollouts, \sys breaks even in 192 (DeepSWE), 228 (SWE-bench), 305 (DAB), and 411 (TB-2.1) tasks---faster than GEPA (371/328/$\infty$) and Meta-Harness (3,496/1,666/$\infty$) on three benchmarks (Table~\ref{tab:search_accounting})---and transfers directly (Section~\ref{sec:harness_transfer}).

\subsection{In-depth Analysis}
\label{sec:indepth}
\subsubsection{Ablation Analysis}
\label{sec:ablation}

\begin{table}[!t]
\centering
\caption{\textbf{Parallel Patch Generation and Hybrid Gating drive GPT-5.5 held-out gains.} Deltas vs.\ \sys (orange: worse).}
\label{tab:ablation_final}
\vskip 0.05in
\small
\setlength{\tabcolsep}{4pt}
\renewcommand{\arraystretch}{1.05}
\resizebox{\linewidth}{!}{%
\begin{tabular}{llrr}
\toprule
\rowcolor{evoGroup}
Benchmark & Variant & Score (\%) $\uparrow$ & Cost (\$/task) $\downarrow$ \\
\midrule
\multirow{3}{*}{SWE-bench}
& \cellcolor{evoRow}\sys & \cellcolor{evoRow}\textbf{76.03} & \cellcolor{evoRow}\textbf{1.0663} \\
& w/ Sequential Editing & 71.28\,{\scriptsize\textcolor{evoOrange}{($-4.75$)}} & 1.0935\,{\scriptsize\textcolor{evoOrange}{($+2.55\%$)}} \\
& w/ Hard Gating & 74.79\,{\scriptsize\textcolor{evoOrange}{($-1.24$)}} & 1.2906\,{\scriptsize\textcolor{evoOrange}{($+21.03\%$)}} \\
\midrule
\multirow{3}{*}{DeepSWE}
& \cellcolor{evoRow}\sys & \cellcolor{evoRow}\textbf{48.45} & \cellcolor{evoRow}\textbf{5.6965} \\
& w/ Sequential Editing & 46.39\,{\scriptsize\textcolor{evoOrange}{($-2.06$)}} & 5.8180\,{\scriptsize\textcolor{evoOrange}{($+2.13\%$)}} \\
& w/ Hard Gating & 47.42\,{\scriptsize\textcolor{evoOrange}{($-1.03$)}} & 6.0101\,{\scriptsize\textcolor{evoOrange}{($+5.51\%$)}} \\
\bottomrule
\end{tabular}}
\end{table}

\begin{figure}[!t]
\centering
\includegraphics[width=1.00\linewidth]{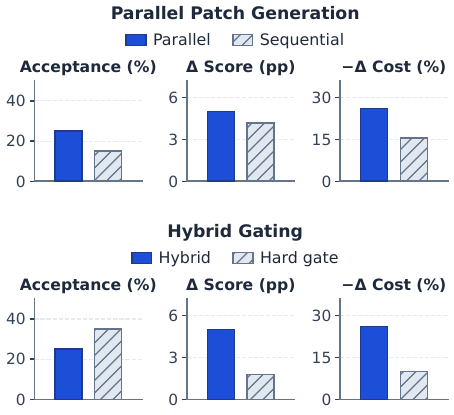}
\caption{\textbf{Parallel Patch Generation raises acceptance (15\% $\rightarrow$ 25\%) and Hybrid Gating more than doubles per-update savings (9.99\% $\rightarrow$ 26.01\%).} GPT-5.5 dynamics.}
\label{fig:evolution_ablation}
\end{figure}

We isolate Parallel Patch Generation, Hybrid Gating, and dependency evidence using GPT-5.5 on SWE-bench and DeepSWE under matched initial harnesses, dev sets, and proposal budgets (Table~\ref{tab:ablation_final}; Figure~\ref{fig:evolution_ablation}, where Parallel and Hybrid share the full \sys runs).

\paragraph{Effect of Parallel Patch Generation.}
Replacing independent proposals and joint merging with sequential editing (keeping Hybrid Gating fixed) cuts cycle acceptance from 25\% to 15\%, reduces average score and cost gains per update (Figure~\ref{fig:evolution_ablation}), and degrades held-out performance on both metrics across both benchmarks (Table~\ref{tab:ablation_final}).

\paragraph{Effect of Hybrid Gating.}
Replacing Hybrid Gating with a hard non-decreasing-score, strictly-lower-cost rule (no screening or staged margins) cuts per-update savings from 26.01\% to 9.99\% (Figure~\ref{fig:evolution_ablation}) and admits three trivial (<5\%) updates vs.\ zero. On held-out sets, Hybrid Gating wins on both benchmarks, beating Hard Gating on SWE-bench by 1.24 points and 17.38\% lower cost (Table~\ref{tab:ablation_final}).

\begin{figure}[!t]
\centering
\includegraphics[width=1.00\linewidth]{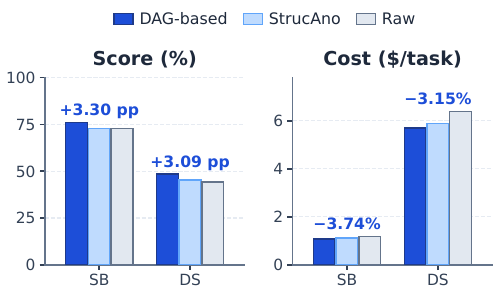}
\caption{\textbf{Support DAG evidence outperforms chronological and structured-annotation baselines on score and cost.} GPT-5.5 results (\% score, \$/task); blue labels mark DAG vs.\ StrucAno.}
\label{fig:evidence_ablation}
\end{figure}

\paragraph{Evidence Representation.}
\label{sec:evidence_representation}
Under a matched ten-cycle budget, we compare Raw (chronological actions/observations), StrucAno (structured step annotations and costs), and DAG (explicit dependencies and patterns). DAG beats StrucAno on both metrics (Figure~\ref{fig:evidence_ablation}): scores rise 3.30 points on SWE-bench and 3.09 on DeepSWE, while costs fall 3.74\% and 3.15\%. By marking downstream-used outputs, the DAG guides whether to narrow, combine, or skip calls (Appendix~\ref{app:typed_label_case}).

\paragraph{Pattern Contributions and Evolved Mechanisms.}
Disabling any pattern on GPT-5.6-Terra SWE-bench raises calls and cost (Appendix~\ref{app:intervention_ablation}): removing Collapse, Merge, or Failure-to-Pivot hurts both score and cost, while removing Skip lifts score (72.93\% to 75.21\%) at steep cost (\$0.1950 to \$0.3117), confirming Skip as a gating-regulated cost--accuracy lever. Across 1,346 proposals (1,170 passing screening: 93.0\% instructions, 87.2\% schemas, 86.5\% executors), tool schemas and executors form most edits---e.g., synthesizing a preflighted \texttt{apply\_edits} batch tool on SWE-bench ($-20.6\%$ dev cost, unchanged 62.5\% score), while DeepSWE uses instruction-only batching ($-20.0\%$ cost). Across accepted SWE-bench updates, staged gating first explores aggressive savings (\$0.3479 to \$0.1667) and then tightens thresholds to recover score to 72.93\% (Appendices~\ref{app:harness_modification_distribution}--\ref{app:accepted_updates}).

\begin{figure*}[!t]
\centering
\includegraphics[width=1.00\linewidth]{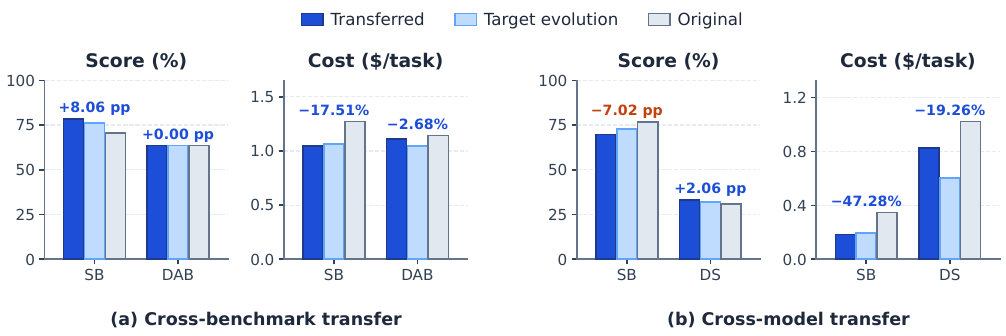}
\caption{\textbf{Evolved harnesses transfer cost savings across unseen benchmarks and backbones without re-evolution.} (a) DeepSWE-evolved GPT-5.5 harness on SWE-bench and DAB; (b) GPT-5.5 harness on GPT-5.6-Terra (blue labels: vs.\ Original).}
\label{fig:harness_transfer}
\label{fig:cross_benchmark_transfer}
\label{fig:cross_model_transfer}
\end{figure*}

\subsubsection{Sensitivity Analysis}
\label{sec:sensitivity_analysis}

We test sensitivity to seeds, development-case selection, and disjoint discovery/validation splits across three GPT-5.6-Terra runs per setting (Figure~\ref{fig:evolution_seed_stability}, Appendix~\ref{app:cost_analysis}).

\paragraph{Stability Across Seeds and Cases.}
With fixed cases, every run lowers cost vs.\ Original on all four benchmarks; scores match or exceed Original on DeepSWE, DAB, and Terminal-Bench across seeds, while SWE-bench trades a modest drop for lower cost. Varying both cases and seeds still lowers cost on every benchmark; score variance widens on SWE-bench, DeepSWE, and DAB, while Terminal-Bench keeps positive score gains across runs.

\paragraph{Disjoint Discovery and Validation Sets.}
With disjoint 8- or 16-task discovery and validation pools per stage (three runs each; 16 tasks raises evolution API cost by +97\% over the shared 16-task default), every run lowers cost across all benchmarks by 13.3\rangesep{}48.4\% (8 tasks) and 12.0\rangesep{}47.8\% (16 tasks). Scaling from 8 to 16 tasks lifts mean scores on every benchmark: 72.93 to 74.52 (SWE-bench), 31.62 to 33.68 (DeepSWE), 43.56 to 49.62 (DAB), and 65.29 to 69.40 (Terminal-Bench), beating Original on the latter three while trailing by 1.44\rangesep{}3.10 points on SWE-bench.

\subsubsection{Harness Transfer}
\label{sec:harness_transfer}
\paragraph{Cross-benchmark transfer.}
Applying the DeepSWE-evolved GPT-5.5 harness to SWE-bench and DAB without re-editing (Figure~\ref{fig:harness_transfer}(a)) cuts cost by 17.51\% on SWE-bench and 2.68\% on DAB vs.\ Original while matching or raising scores; transfer beats target evolution on both metrics on SWE-bench while target evolution saves more on DAB, reflecting transferable workflow habits such as batched reads.
\paragraph{Cross-model transfer.}
Reusing the GPT-5.5 harness directly on GPT-5.6-Terra (Figure~\ref{fig:harness_transfer}(b)) cuts cost by 47.28\% on SWE-bench and 19.26\% on DeepSWE vs.\ Original, raising DeepSWE score from 30.93\% to 32.99\% while dropping SWE-bench from 76.65\% to 69.63\%, showing strong cross-backbone cost transfer, though target-model gating helps preserve peak accuracy.

\subsubsection{Dependency Evidence Reliability}
\label{sec:dag_quality}
\begin{table}[!t]
\centering
\caption{\textbf{Support DAG annotators reach 84.5\%--99.0\% recall.} Audit of 8 trajectories (148 steps, 194 edges).}
\label{tab:annotation_audit}
\vskip 0.04in
\small
\setlength{\tabcolsep}{3.5pt}
\renewcommand{\arraystretch}{1.02}
\resizebox{\linewidth}{!}{%
\begin{tabular}{lrrrrr}
\toprule
\rowcolor{evoGroup}
Annotator & Edges & Type & State & Recall & Complete \\
\midrule
\rowcolor{evoRow}
GPT-5.5 & 418 & \textbf{88.5} & \textbf{98.0} & \textbf{99.0} & \textbf{98.5} \\
DeepSeek-V4-Flash & 420 & 75.7 & 98.0 & 92.8 & 89.7 \\
GPT-5.6-Terra & 235 & 81.1 & 97.3 & 84.5 & 84.6 \\
\bottomrule
\end{tabular}}
\end{table}

Two reviewers independently audited eight trajectories across all benchmarks (148 steps; 8.41\% initial disagreement, 2.03\% unresolved). In Table~\ref{tab:annotation_audit}, Type/State measure step-label accuracy, Recall measures reachability (194 edges), and Complete measures full evidence retention (136 dependent steps); GPT-5.5 reaches 99.0\% recall and 98.5\% completeness. Adding 10\% random edges (Corrupted DAG, GPT-5.6-Terra) still cuts cost by 17.85\%--42.09\% vs.\ Original within 1.37 points of unperturbed runs (Table~\ref{tab:dag_perturbation}, Appendix~\ref{app:dag_quality}), since the DAG proposes edits while Hybrid Gating validates them empirically.

\section{Related Work}
\label{sec:related_work}

\paragraph{Cost-Effective Inference and Agent Control.}
Early LLM cost-control methods explored batch prompting, model cascades, and prompt compression~\citep{fan2023batcher,chen2023frugalgpt,jiang2023llmlingua,pan2024llmlingua2}. For multi-step agents, Efficient Agents tunes model, planning, tool, and memory configurations~\citep{wang2025efficientagents}, MaAS searches query-dependent multi-agent supernets to trim redundant calls~\citep{zhang2025maas}, and QLASS guides stepwise inference via Q-value search~\citep{lin2025qlass}. At runtime, AgentDiet prunes redundant steps via reflection~\citep{xiao2026trajectoryreduction}, ZipAct compresses history into a compact state~\citep{pan2026zipact}, SWE-Pruner filters code lines by reading intent~\citep{wang2026swepruner}, TACO refines terminal context filters~\citep{ren2026taco}, and EET triggers experience-driven early stopping~\citep{guo2026eet}. Rather than trimming traces or halting runs after costs accrue, \sys prevents avoidable interactions upfront through reusable harness edits, preserving prefix-cache reuse and complementing runtime controls.

\paragraph{Agent Optimization and Harness Evolution.}
Beyond weight-level agentic training~\citep{schick2023toolformer,pan2025swegym,fan2026deepprep} and single-trajectory verbal reflection~\citep{shinn2023reflexion,madaan2023selfrefine}, prompt, workflow, and harness evolution optimize reusable agent artifacts from execution feedback---spanning evolutionary prompt search~\citep{fernando2024promptbreeder}, workflow optimization~\citep{zhuge2024gptswarm,hu2025adas,zhang2025aflow}, declarative compilation~\citep{khattab2024dspy}, reflective Pareto prompt evolution (GEPA)~\citep{agrawal2026gepa}, and end-to-end harness optimization (Meta-Harness)~\citep{lee2026metaharness}. Recent systems also synthesize action checkers~\citep{lou2026autoharness}, adapt interfaces~\citep{xu2026lifeharness}, cluster failures for regression edits~\citep{zhang2026selfharness}, maintain gene banks~\citep{luo2026gsme}, or train editors and co-evolve weights~\citep{shao2026harnessr1,fan2026helix}. \sys targets cost-constrained harness evolution under fixed weights via support-DAG discovery, parallel merging, and Hybrid Gating.

\section{Conclusion}
\label{sec:conclusion}

We presented \sys, a dependency-guided harness self-evolution framework that reduces agent inference cost under fixed weights, converting support-DAG opportunities into reusable edits validated via parallel merging and staged Hybrid Gating. Across four benchmarks and three backbones, \sys cuts cost in all 12 settings by 22.7\% on average while preserving or improving score in 10 (+1.89 mean points), breaks even in 192--411 tasks, and transfers savings across benchmarks and models as auditable diffs. Future work includes pairing lightweight auxiliary models with stronger backbones, extending gating to verifier-free tasks, and combining offline harness evolution with prefix-cache-aware runtime controls.

\FloatBarrier
\clearpage
\section*{Impact Statement}
This paper advances cost-effective LLM agents through dependency-guided harness self-evolution under fixed model weights. By reducing redundant multi-turn inference calls and tokens by over 20\% on average without retraining, \sys lowers the monetary, computational, and energy footprint of deploying capable agents, helping broaden access to agentic tooling for resource-constrained practitioners and researchers. At the same time, autonomous modification of executable agent harnesses introduces potential dual-use and operational safety risks if deployed without safeguards---for example, overly aggressive edits could bypass safety checks or produce unintended side effects in host environments. In our framework, all harness edits are bounded to explicit workspace interfaces, evaluated inside isolated container sandboxes, and validated against automated regression tests before acceptance; we recommend maintaining sandboxed execution and human-in-the-loop review before deploying evolved harnesses in production systems.

\bibliography{references}
\bibliographystyle{icml2027}

\clearpage
\appendix

\section{Detailed Formulation and Evolution Rules}
\label{app:method_details}
We detail trajectory representation, pattern detection, and harness acceptance criteria.

\subsection{Cost-Saving Opportunity Discovery}
\label{app:sec:pattern_discovery}

This stage identifies cost-saving opportunities as groups of observed interactions that may be skipped, combined, or replaced by an earlier change of approach.
A trajectory records temporal order, but that order alone does not establish which earlier results support a later decision.
\sys reconstructs these dependencies and uses operation annotations to distinguish {potentially unnecessary interactions}, serial workflows, independent operations, and failed approaches.
{Figure~\ref{fig:pattern_discovery} illustrates how dependency and outcome evidence supports these candidate interventions.}
The output is a collection of pattern instances with source evidence for the optimizer.
Whether an opportunity produces actual savings is assessed through rollout validation in Section~\ref{app:sec:harness_evolution}.

\subsubsection{Support DAG Construction}

We construct one graph node for each interaction, retaining its action, observation, inference cost, and a local annotation of the operation.
Let $c_t$ be its round cost from Equation~\eqref{eq:trajectory_cost} and let $\alpha_t$ collect four annotation fields.
The operation type $\rho_t$ distinguishes reading, writing, execution, and verification.
The status $y_t$ records whether the operation succeeds, and the resource set $\mathcal{R}_t$ lists the files or database objects it touches.
The outcome signature $\phi_t$ briefly describes the returned result so that related interactions can be compared.
We represent node $v_t$ as
\begin{equation}
\begin{gathered}
v_t=(a_t,o_t,c_t,\alpha_t),\\ \alpha_t=(\rho_t,y_t,\mathcal{R}_t,\phi_t).
\end{gathered}
\label{app:eq:interaction_node}
\end{equation}

A language-model annotator receives the task and the model-visible trajectory prefix ending at $v_t$.
It generates the local annotation $\alpha_t$ and a direct dependency set $D_t$ satisfying
\begin{equation}
D_t\subseteq\{v_1,\ldots,v_{t-1}\}.
\label{app:eq:direct_dependencies}
\end{equation}
A node $v_s$ is included in $D_t$ only if information or an artifact produced by $v_s$ is directly used by interaction $v_t$.
The annotator is not given hidden validation code or reference answers.

Let $\mathcal{V}_{\tau}$ be the interaction-node set and $\mathcal{E}_{\tau}$ the directed edges induced by the dependency sets.
The support DAG $G_{\tau}$ is defined as
\begin{equation}
\begin{aligned}
\mathcal{V}_{\tau}&=\{v_1,\ldots,v_T\},\\
\mathcal{E}_{\tau}&=\{(v_s,v_t):v_s\in D_t\},\\
G_{\tau}&=(\mathcal{V}_{\tau},\mathcal{E}_{\tau}).
\end{aligned}
\label{app:eq:support_dag}
\end{equation}
Since each dependency points from an earlier interaction to a later one, $G_{\tau}$ is acyclic.
These edges describe dependencies in the observed rollout, so the absence of an edge does not establish that an interaction can be omitted on every execution path.

\subsubsection{Cost Pattern Detection}

Let $\mathcal{V}_{\mathrm{term}}$ contain interactions that submit the final answer or perform terminal validation visible to the agent.
The dependency closure $\closure(\tau)$ contains these terminal nodes and their ancestors, where $\operatorname{Anc}_{G_{\tau}}$ returns all ancestors in the support DAG:
\begin{equation}
\closure(\tau)=\mathcal{V}_{\mathrm{term}}\cup\operatorname{Anc}_{G_{\tau}}(\mathcal{V}_{\mathrm{term}}).
\label{app:eq:dependency_closure}
\end{equation}
The closure identifies interactions that support the terminal result through reconstructed dependencies.
The four patterns are organized by their supporting evidence rather than a single mutually exclusive rule. Dependency structure supports skipping, collapsing, and batching via closure membership and serial or independent relationships, further constrained by operation annotations and resource checks. Failure and recovery outcomes support earlier pivoting, with the DAG retaining the surrounding context.
Because the DAG provides the closure for Skippable, internal data flow for Collapsible, and predecessor relationships for Mergeable, temporal order alone is insufficient to detect these patterns.

\paragraph{Skippable Interactions.}
A skippable candidate is a maximal temporally contiguous segment of at least two interactions outside $\closure(\tau)$.
Requiring at least two steps avoids isolated omissions and focuses evidence on sustained sequences of avoidable interactions.
Because none of its nodes supports the terminal result through the reconstructed dependencies, the patch generator uses this segment to infer a reusable skipping condition, which is then verified through rollout validation.

\paragraph{Collapsible Interactions.}
A collapsible candidate is a successful serial path inside $\closure(\tau)$ whose intermediate outputs are consumed only by later nodes on the same path.
If the final environment state and downstream information can be preserved by one bounded composite tool interaction, a path of $m\geq 2$ model rounds can potentially be reduced to one round.
This structural condition guides composite-tool proposals from the supplied trajectory evidence.
The generated patch must specify the operation, its output bounds, and its failure behavior.

\paragraph{Mergeable Interactions.}
A mergeable candidate contains two to four successful tool interactions inside $\closure(\tau)$ with identical direct dependency sets and no recorded dependency between group members.
Their operation types and structured outputs must be compatible.
For write operations, the touched resource sets must be non-empty and pairwise disjoint.
The upper bound limits the number of operations represented by one example, while the proposed tool separately bounds its returned observations.
For a group of interactions $B$, replacing the group with one bounded batched interaction can save up to $|B|-1$ model rounds.

\paragraph{Failure-to-Pivot Interactions.}
A failure-to-pivot candidate begins with at least two consecutive failed interactions immediately followed by a successful interaction.
The operation and resource annotations help the generator assess whether the recovery suggests an earlier change of approach.
The evidence includes the segment's predecessors in the support DAG to retain the context of the failure.
Failed nodes need not lie outside $\closure(\tau)$, since observing a failure can directly support the successful next decision.
Likewise, recovery need not share all predecessors with the failed attempt.
The patch generator uses the failure and recovery evidence to propose an instruction, skill, or executor check that recognizes a similar stalled state earlier.
The resulting behavior depends on the observed failure condition, without requiring a fixed retry limit for every task.

Pattern instances may overlap.
For example, a failed retry segment outside the closure can support both skipping and an earlier pivot.
We retain both interpretations with their source interactions rather than imposing a mutually exclusive label.
Merging reconciles overlapping edits, whose proposed savings are not added together.
Only the cost of the combined harness is used for acceptance.

We group the trajectory evidence across evolution tasks before passing it to harness optimization.
By presenting recurring behavior together, the batches give patch generators evidence beyond a single task-specific event.
The observed round cost $c_t$ describes the expense of the recorded execution, not the cost that a replacement would incur.
Fewer model rounds need not yield lower inference cost if a composite tool returns more tokens or adds a large permanent schema.
We use structural opportunities to propose edits and measured inference cost to decide acceptance, without assuming calibrated monetary savings per pattern instance.

\subsection{Validated Harness Evolution}
\label{app:sec:harness_evolution}

\begin{figure*}[!t]
\centering
\includegraphics[width=\linewidth]{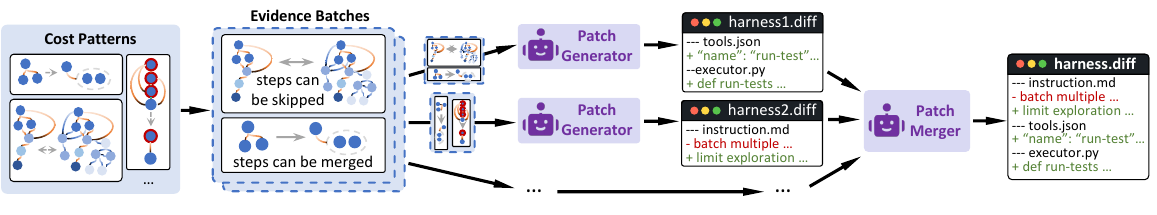}
\caption{\textbf{Decoupling parallel patch generation from joint merging prevents order dependence and prompt bloat.} Multiple generators propose isolated diffs from a shared harness snapshot, and a merger reconciles compatible cross-component edits before rollout validation.}
\label{fig:parallel_evolution}
\end{figure*}

This stage converts discovered cost-saving opportunities into reusable harness changes and tests whether they meet the optimization objective.
The detected patterns specify behavior to revise, but an edit may need to span several harness components.
Processing patterns one at a time and immediately applying each edit makes later proposals depend on the preceding changes.
Repeated additions to the instructions can also accumulate redundant rules.
\sys generates proposals independently and reconciles them through merging, as shown in Figure~\ref{fig:parallel_evolution}.

Hybrid Gating screens patches before merging and evaluates the combined candidate through paired rollouts.
The optimizer returns either an accepted harness for the next cycle or the unchanged current harness.

\subsubsection{Parallel Patch Generation}

At evolution cycle $k$, the pattern collection is divided into $M_k$ bounded batches, with $\mathcal{P}^{(k)}_j$ denoting batch $j$.
The patch generator $A_{\mathrm{evo}}$ receives the current harness snapshot $\harness^{(k)}$ and one batch, then produces a diff $\Delta_j^{(k)}$:
\begin{equation}
\Delta_j^{(k)}=A_{\mathrm{evo}}\left(\harness^{(k)},\mathcal{P}^{(k)}_j\right),\qquad j=1,\ldots,M_k.
\label{app:eq:parallel_patch_proposals}
\end{equation}
The output $\Delta_j^{(k)}$ is a diff over one or more components in $(I,S,\Omega,E)$.
Each diff remains linked to the pattern batch that motivated it.
The patch-level gate uses this link to check whether trajectory evidence supports the edit.
No generator modifies the shared harness snapshot.

\subsubsection{Patch Merging}

Let $g_{\mathrm{patch},j}^{(k)}\in\{0,1\}$ denote the patch-level decision defined in Section~\ref{app:sec:hybrid_gating}.
We collect the retained proposal indices in $\mathcal{J}^{(k)}$ as follows:
\begin{equation}
\mathcal{J}^{(k)}=\left\{j:g_{\mathrm{patch},j}^{(k)}=1\right\}.
\label{app:eq:retained_patch_indices}
\end{equation}
If $\mathcal{J}^{(k)}$ is empty, the cycle terminates without a candidate harness.
Otherwise, the merger $A_{\mathrm{merge}}$ receives the current harness, retained diffs, and source evidence.
It produces a merged diff $\overline{\Delta}^{(k)}$, which the application operator $\oplus$ installs to form the candidate harness $\widetilde{\harness}^{(k+1)}$:
\begin{equation}
\begin{aligned}
\overline{\Delta}^{(k)}&=A_{\mathrm{merge}}\bigl(\harness^{(k)},\{(\Delta_j^{(k)},\mathcal{P}_j^{(k)})\}_{j\in\mathcal{J}^{(k)}}\bigr),\\
\widetilde{\harness}^{(k+1)}&=\harness^{(k)}\oplus\overline{\Delta}^{(k)}.
\end{aligned}
\label{app:eq:harness_patch}
\end{equation}

The merger removes duplicated or superseded behavior and resolves overlapping source edits.
This consolidation also controls recurring prompt cost.
Instructions, skill content, and tool schemas consume input tokens whenever they are included in a model call, even on tasks that do not benefit from the new capability.
The generator is instructed to account for this overhead, and the merger keeps the combined harness concise rather than concatenating proposals.
This overhead enters directly into the token-based inference cost in Equation~\eqref{eq:trajectory_cost}.

The merger checks compatibility among instructions, skills, tool schemas, and executor code.
If the retained changes cannot all be reconciled, the merger can keep a compatible subset or return an empty diff.
A shared snapshot prevents proposals from inheriting earlier edits within the cycle.
The merger checks compatibility, and rollout validation evaluates combined behavior.

\subsubsection{Hybrid Gating}
\label{app:sec:hybrid_gating}

Hybrid Gating combines semantic screening without environment rollouts and empirical validation through paired execution.
The patch-level gate uses deterministic checks and a language-model judge to screen proposals before merging.
This screening allocates rollout budget to the candidates that survive the first check.
It still incurs judge-call cost, but avoids paired benchmark execution for each individual proposal.
The iteration-level gate then spends that execution budget on the combined harness, whose effects cannot be established by semantic judgment alone.
In the gating ablation, the first check rejects 17 of 160 proposals before merging (Section~\ref{sec:ablation}).

\paragraph{Patch-Level Gate}

For a candidate diff $\Delta$, let $d(\Delta)\in\{0,1\}$ indicate whether the diff applies cleanly and whether all modified configuration files, schemas, and source files can be parsed or compiled.
Proposals that fail this deterministic check are rejected directly.

A language-model judge evaluates each valid patch against its source pattern batch $\mathcal{P}$.
It checks whether the proposed behavior can be reused across tasks and could remove or combine the identified interactions.
The cost assessment weighs the expected reduction in model decisions and redundant output against permanent instruction and tool-schema overhead.
It also checks task-behavior preservation, agreement among modified components, and evidence for its scope.

Let $R_{\max}$ be the number of gating stages and $\eta_r$ the minimum semantic score at stage $r$.
We tighten screening as evolution advances, with $\eta_1\leq\eta_2\leq\cdots\leq\eta_{R_{\max}}$.
The active stage $r_k$ depends on the number of accepted updates before cycle $k$, as defined in Equation~\ref{app:eq:gating_stage}.
Using $\mathbf{1}[\cdot]$ for the indicator function, the patch decision is
\begin{equation}
\begin{gathered}
g_{\mathrm{patch},j}^{(k)}=\mathbf{1}\Bigl[\begin{gathered}d(\Delta_j^{(k)})=1\\ {}\land{} s_{\mathrm{judge}}(\Delta_j^{(k)},\mathcal{P}_j^{(k)})\geq\eta_{r_k}\end{gathered}\Bigr].
\end{gathered}
\label{app:eq:patch_gate}
\end{equation}
The retained patches proceed to merging and paired rollout validation.

\paragraph{Iteration-Level Gate}

The iteration-level gate compares the current and candidate harnesses through paired execution.
Let $\harness_0^{(k)}$ denote the current harness and $\harness_1^{(k)}$ the candidate:
\begin{equation}
\harness_0^{(k)}=\harness^{(k)},\qquad \harness_1^{(k)}=\widetilde{\harness}^{(k+1)}.
\label{app:eq:reference_candidate_harness}
\end{equation}
The two harnesses are executed on the same validation set $\mathcal{V}^{(k)}$ using identical model configurations, environments, and resource limits.

Every validation task remains in the task-score denominator.
An execution error or missing run receives a score of zero.
For the cost comparison, let $\mathcal{O}^{(k)}\subseteq\mathcal{V}^{(k)}$ contain tasks that finish without infrastructure or harness execution errors under both harnesses.
For either harness $\harness'$, let $\widehat{\utility}_k$ be its mean score over the full validation set and $\widehat{\cost}_k$ its mean cost over the common error-free set:
\begin{equation}
\begin{aligned}
\widehat{\utility}_k(\harness')&=\frac{1}{|\mathcal{V}^{(k)}|}\sum_{x\in\mathcal{V}^{(k)}}\utility\bigl(\tau(x;\harness'),x\bigr),\\
\widehat{\cost}_k(\harness')&=\frac{1}{|\mathcal{O}^{(k)}|}\sum_{x\in\mathcal{O}^{(k)}}\cost\bigl(\tau(x;\harness')\bigr).
\end{aligned}
\label{app:eq:validation_metrics}
\end{equation}
The first definition keeps failed runs in task-performance evaluation.
The second excludes apparent savings caused by infrastructure or harness execution errors.

At stage $r$, let $p_r\in(0,1]$ denote the minimum fraction of the current harness's task score that the candidate must retain, and let $\gamma_r<0$ denote the largest allowed relative cost change.
A more negative $\gamma_r$ requires a larger cost reduction.
We use increasingly strict stages satisfying
\begin{equation}
\begin{gathered}
p_1\leq p_2\leq\cdots\leq p_{R_{\max}},\\ \gamma_1\geq\gamma_2\geq\cdots\geq\gamma_{R_{\max}}.
\end{gathered}
\label{app:eq:gate_monotonicity}
\end{equation}

Only an accepted harness update advances the stage.
Let $g_{\mathrm{iter}}^{(\ell)}$ indicate whether cycle $\ell$ was accepted.
The active stage at cycle $k$ is
\begin{equation}
r_k=\min\left\{1+\sum_{\ell<k}g_{\mathrm{iter}}^{(\ell)},R_{\max}\right\}.
\label{app:eq:gating_stage}
\end{equation}
Rejected cycles, even before rollout validation, have $g_{\mathrm{iter}}^{(\ell)}=0$ and do not advance the stage.

The merged candidate is accepted only when a valid paired cost comparison is available, the required task performance is retained, and the required cost reduction is achieved:
\begin{equation}
\begin{aligned}
g_{\mathrm{iter}}^{(k)}=\mathbf{1}\Biggl[&|\mathcal{O}^{(k)}|>0\\
&{}\land\widehat{\utility}_k(\harness_1^{(k)})\geq p_{r_k}\widehat{\utility}_k(\harness_0^{(k)})\\
&{}\land\frac{\widehat{\cost}_k(\harness_1^{(k)})-\widehat{\cost}_k(\harness_0^{(k)})}{\widehat{\cost}_k(\harness_0^{(k)})}\leq\gamma_{r_k}\Biggr].
\end{aligned}
\label{app:eq:iteration_gate}
\end{equation}
If $g_{\mathrm{iter}}^{(k)}=1$, the candidate becomes the current harness for the next cycle.
Otherwise, the previous harness is retained.
Let $K_{\max}$ be the maximum number of evolution cycles.
Evolution ends when the final stage accepts an update or the cycle budget $K_{\max}$ is exhausted.

The relative score floor serves as a local search criterion for the deployment objective in Equation~\eqref{eq:harness_optimization}.
Early stages allow limited score margins to explore cost-saving edits, while later stages tighten retention.
We evaluate the final cost and performance trade-off on held-out tasks in Section~\ref{sec:experiments}.

\subsection{Proof of Proposition~\ref{prop:hybrid_gating}}
\label{app:proof_prop1}

\begin{proof}
Let $k_1 < k_2 < \cdots < k_m$ denote the evolution cycles at which the iteration-level gate accepts a candidate update ($g_{\mathrm{iter}}^{(k_j)} = 1$), and define $\harness^{[0]} = \harness^{(0)}$ and $\harness^{[j]} = \widetilde{\harness}^{(k_j+1)}$ for $j = 1, \dots, m$.
By Equation~\eqref{app:eq:gating_stage}, rejected cycles ($g_{\mathrm{iter}}^{(\ell)} = 0$) leave both the active harness and the gating stage unchanged. Hence, at the $j$-th accepted cycle $k_j$, the active stage is $r_{k_j} = \min\{j, R_{\max}\}$, the reference harness is $\harness_0^{(k_j)} = \harness^{[j-1]}$, and the candidate harness is $\harness_1^{(k_j)} = \harness^{[j]}$.

Since $g_{\mathrm{iter}}^{(k_j)} = 1$ in Equation~\eqref{app:eq:iteration_gate} and $\mathcal{O}^{(k_j)} = \mathcal{V}$ at each accepted cycle, the paired cost and utility inequalities hold on the common validation set $\mathcal{V}$:
\begin{align*}
\widehat{\cost}(\harness^{[j]}) &\le (1 + \gamma_{r_{k_j}})\,\widehat{\cost}(\harness^{[j-1]}), \\
\widehat{\utility}(\harness^{[j]}) &\ge p_{r_{k_j}}\,\widehat{\utility}(\harness^{[j-1]}).
\end{align*}
Because evolution terminates upon acceptance at stage $R_{\max}$, we have $m \le R_{\max}$ and therefore $r_{k_j} = j$ for every $j \in \{1, \dots, m\}$.
Since $1 + \gamma_j > 0$ and $p_j > 0$ for all $j$, multiplying these inequalities inductively over $j = 1, \dots, m$ gives
\begin{align*}
\widehat{\cost}(\harness^{[m]}) &\le \widehat{\cost}(\harness^{[0]}) \prod_{r=1}^{m}(1 + \gamma_r), \\
\widehat{\utility}(\harness^{[m]}) &\ge \widehat{\utility}(\harness^{[0]}) \prod_{r=1}^{m} p_r,
\end{align*}
which establishes~\eqref{eq:prop_bounds}.

Finally, for general cycles where execution errors may occur, $\widehat{\cost}_k$ in Equation~\eqref{app:eq:validation_metrics} is evaluated strictly on the paired error-free subset $\mathcal{O}^{(k)} \subseteq \mathcal{V}^{(k)}$ with the guard $|\mathcal{O}^{(k)}| > 0$, while any errored task receives zero utility in $\widehat{\utility}_k$. Thus, an edit that triggers early crashes or infrastructure failures cannot lower $\widehat{\cost}_k$ via truncated failed trajectories and is penalized directly in $\widehat{\utility}_k$.
\end{proof}

\section{Implementation and Experimental Protocols}
\label{app:implementation_protocols}

\subsection{Baseline Implementations}
\label{app:baseline_details}

\paragraph{Common execution interface.}
Original uses the unmodified \texttt{mini-swe-agent} task-solving loop~\citep{mini2025sweagent}.
The runtime baselines retain its task instructions, native tool interface, and benchmark verifier.
These controls operate during execution, whereas GEPA and Meta-Harness revise a harness before held-out evaluation.
The descriptions distinguish baseline mechanisms from their Harbor adaptations.
Primary and auxiliary model calls during task execution contribute to the reported inference cost, while offline experience extraction and harness search are excluded.

\paragraph{AgentDiet.}
AgentDiet compresses selected trajectory steps using their surrounding context~\citep{xiao2026trajectoryreduction}.
The compressor receives an XML representation and a target step identifier.
It removes irrelevant or duplicated text while preserving useful details and structural markers.
The Harbor adapter rejects empty or length-truncated compression outputs and retains the usage records of both compressor calls and replaced messages.

\paragraph{ZipAct.}
ZipAct separates state initialization, action generation, and state updating~\citep{pan2026zipact}.
The actor receives the immutable task, a compact Goal-World-Constraint state, and the latest observation instead of the full history.
The updater retains durable facts, active objectives, and negative constraints.
The Harbor adaptation bounds the state and adds action-budget-dependent guidance for editing, verification, and submission.

{Compact state introduces an information-retention trade-off in coding tasks. ZipAct updates the previous state using the latest action and observation, so earlier evidence remains available to the actor only if it is retained in the state or retrieved again. The updater must therefore select information before its relevance to later debugging is fully known. For an illustrative example, a test may report that a parser returns an empty list where \texttt{None} is expected. A state that retains only that the parser test fails loses the distinction between an absent value and an explicitly empty collection. If a later edit depends on that distinction, the actor must inspect the test or rerun it to recover the evidence, or risk applying an incorrect fix. Such repeated inspection can offset savings from shorter model inputs. This causes the poor performance as illustrated in Table~\ref{tab:main_results}.}

\paragraph{EET.}
EET augments the task prompt with retrieved experience and requests confidence assessments at execution checkpoints~\citep{guo2026eet}.
The adapter uses the upstream experience store and TF-IDF retrieval.
A confidence response supplies a score from 0 to 100.
The subsequent completion prompt requests submission only if the artifact is complete and verified, and otherwise permits continued execution.
The standard task-solving and submission interface remains unchanged.

\paragraph{Self-evolution search space and objective.}
All evolution methods share the same initial harness, editable artifacts, 16 development tasks, model configuration, and upper limits on cycles, proposals, and rollout evaluations, while retaining their native search mechanisms. GEPA uses Pareto-based parent selection, Meta-Harness uses proposer-driven archive search, and \sys uses Hybrid Gating.
To adapt GEPA and Meta-Harness for joint cost and performance optimization, both baselines evaluate each development task $x$ with the same composite score:
\begin{equation}
s_{\mathrm{cost}}(x) = r(x) + \frac{1/32}{1 + c(x) / \bar{c}_0},
\label{app:eq:baseline_cost_obj}
\end{equation}
where $r(x)$ is the task reward, $c(x)$ is the task API cost, and $\bar{c}_0$ is the mean development cost of the initial harness. The $1/32$ weight ensures that task accuracy remains the primary objective while strictly preferring lower-cost candidates at comparable accuracy.

\paragraph{GEPA.}
We use the upstream optimizer's reflective mutation, instance-level Pareto parent selection, and minibatch comparison~\citep{agrawal2026gepa}.
The three harness files form one JSON component, allowing mutations to coordinate their interfaces.
Reflection receives four development cases with reward, cost, and ordered execution feedback.
Trace fields are bounded for the reflection context, while complete traces remain archived.
The development tasks serve both search-internal training and validation, without exposing held-out tasks.

\paragraph{Meta-Harness.}
The proposer queries a read-only archive of candidate code, scores, and raw traces through filesystem tools~\citep{lee2026metaharness}.
It selects an archived parent, writes a complete candidate, checks its interface, and submits the parent identifier and a hypothesis.
The outer controller evaluates and archives the candidate.
This adaptation restricts the original code-search interface to the three harness artifacts.
Neither self-evolution baseline receives \sys's dependency patterns, parallel patch merger, or Hybrid Gating.

\paragraph{Search budgets and Hybrid Gating hyperparameters.}
Within each benchmark and backbone setting, GEPA, Meta-Harness, and \sys share the same initial harness, 16 reserved tasks, editable artifacts, and upper limits on cycles, proposals, and rollout evaluations.
For \sys, Hybrid Gating uses an explicit four-stage schedule ($R_{\max}=4$: Explore, Stabilize, Converge, and Finalize) that advances only after an accepted update. Table~\ref{tab:gating_hyperparams} lists the exact stage thresholds, including the weighted semantic judge score $\eta_r$, per-criterion judge minimums, score-retention floor $p_r$, relative cost cap $\gamma_r$, and maximum additional binary task failures allowed during early exploration.

\begin{table}[!t]
\centering
\small
\setlength{\tabcolsep}{3.5pt}
\renewcommand{\arraystretch}{1.08}
\resizebox{\linewidth}{!}{%
\begin{tabular}{lccccc}
\toprule
\rowcolor{evoGroup}
Stage ($r$) & $\eta_r$ & Judge Min.$^\dagger$ & $p_r$ & $\gamma_r$ & Max Add. Fail \\
\midrule
1. Explore & 2.2 & (1, 1, 3, 3, 1) & 0.87 & $-5\%$ & 1 \\
2. Stabilize & 2.5 & (1, 2, 3, 3, 1) & 0.87 & $-10\%$ & 1 \\
3. Converge & 2.7 & (2, 2, 3, 3, 2) & 0.92 & $-10\%$ & 1 \\
\rowcolor{evoRow}
4. Finalize & \textbf{2.9} & (2, 3, 3, 3, 2) & \textbf{1.00} & \textbf{$-15\%$} & \textbf{0} \\
\bottomrule
\end{tabular}}
\caption{Exact four-stage Hybrid Gating hyperparameters. $^\dagger$Per-criterion semantic judge minimums correspond to (generality, cost reduction, correctness, consistency, evidence alignment).}
\label{tab:gating_hyperparams}
\end{table}

\subsection{Prompt Structures}
\label{app:prompt_structures}
Figures~\ref{fig:evocost_prompts} and~\ref{fig:baseline_prompts} summarize the role, input, constraints, and output of each prompt interface.
The Markdown templates in \texttt{prompt/} follow the same structure.
These are abbreviated descriptions of the implemented prompts rather than verbatim execution strings.

\paragraph{Auxiliary prompt interfaces.}
Dependency annotation uses \texttt{SYSTEM\_PROMPT} in \texttt{src/evolve/\_coat\_annotator.py}. It receives the task, trajectory prefix, and current step, then returns supporting earlier steps and an operation type. Patch generation in \texttt{src/evolve/\_coat\_prompt.py} receives the shared harness, pattern evidence, and rejection memory, and proposes a reusable change to the editable artifacts. Semantic judging in \texttt{src/evolve/\_coat\_runtime.py} checks the staged diff against the source evidence for correctness, reusability, savings, and interface consistency. Patch merging in \texttt{src/evolve/\_coat\_patch\_merger.py} reconciles retained edits and returns a coherent harness. Figure~\ref{fig:evocost_prompts} summarizes the input and output contracts.

\begin{figure*}[!t]
\centering
\setlength{\fboxsep}{6pt}
\fbox{\begin{minipage}[t]{0.455\linewidth}
\small\raggedright
\textbf{Dependency annotation}\par\smallskip
\textbf{Input:} task, trajectory prefix, current step.\par
\textbf{Instruction:} identify supporting earlier steps and classify the operation.\par
\textbf{Output:} dependency indices and operation type as JSON.
\end{minipage}}\hfill
\fbox{\begin{minipage}[t]{0.455\linewidth}
\small\raggedright
\textbf{Parallel Patch Generation}\par\smallskip
\textbf{Input:} shared harness, pattern evidence, rejection memory.\par
\textbf{Instruction:} make one reusable cost-saving change across allowed artifacts.\par
\textbf{Output:} coherent patch or no change.
\end{minipage}}
\par\medskip
\fbox{\begin{minipage}[t]{0.455\linewidth}
\small\raggedright
\textbf{Patch screening}\par\smallskip
\textbf{Input:} staged diff, harness, source evidence.\par
\textbf{Instruction:} assess reusability, savings, correctness, consistency, and evidence.\par
\textbf{Output:} criterion scores and blocking issues.
\end{minipage}}\hfill
\fbox{\begin{minipage}[t]{0.455\linewidth}
\small\raggedright
\textbf{Patch merging}\par\smallskip
\textbf{Input:} current harness, retained patches and evidence.\par
\textbf{Instruction:} reconcile overlaps and check interfaces without adding unrelated edits.\par
\textbf{Output:} merged artifacts or unchanged harness.
\end{minipage}}
\par\medskip
\fbox{\begin{minipage}[t]{0.455\linewidth}
\small\raggedright
\textbf{Installed-harness validation}\par\smallskip
\textbf{Input:} installed candidate, diff, disposable codebase.\par
\textbf{Instruction:} execute bounded checks without modifying the harness.\par
\textbf{Output:} passed and failed checks as JSON.
\end{minipage}}\hfill
\fbox{\begin{minipage}[t]{0.455\linewidth}
\small\raggedright
\textbf{Shared evolution constraints}\par\smallskip
\textbf{Editable:} tool schemas, executor, instructions.\par
\textbf{Preserve:} native bash, bounded outputs, visible errors, and interface consistency.\par
\textbf{Exclude:} hidden answers, held-out evidence, and hard-coded task solutions.
\end{minipage}}
\caption{Structural prompt templates for \sys. The shared constraints apply to harness evolution. Paired score and cost acceptance is computed separately by the controller.}
\label{fig:evocost_prompts}

\end{figure*}
\begin{figure*}[!t]
\centering
\setlength{\fboxsep}{6pt}
\fbox{\begin{minipage}[t]{0.455\linewidth}
\small\raggedright
\textbf{Original}\par\smallskip
\textbf{Input:} task and interaction history.\par
\textbf{Instruction:} follow the standard task, tool, and submission rules.\par
\textbf{Output:} native action or submission.
\end{minipage}}\hfill
\fbox{\begin{minipage}[t]{0.455\linewidth}
\small\raggedright
\textbf{AgentDiet}\par\smallskip
\textbf{Input:} XML context and target step.\par
\textbf{Instruction:} remove irrelevant or duplicated content while retaining useful details.\par
\textbf{Output:} compressed target step only.
\end{minipage}}
\par\medskip
\fbox{\begin{minipage}[t]{0.455\linewidth}
\small\raggedright
\textbf{ZipAct}\par\smallskip
\textbf{Initialize:} task $\rightarrow$ compact state.\par
\textbf{Act:} state and latest observation $\rightarrow$ action.\par
\textbf{Update:} prior state, action, observation $\rightarrow$ goals, facts, constraints.
\end{minipage}}\hfill
\fbox{\begin{minipage}[t]{0.455\linewidth}
\small\raggedright
\textbf{EET}\par\smallskip
\textbf{Retrieve:} task $\rightarrow$ relevant experience.\par
\textbf{Assess:} execution evidence $\rightarrow$ confidence score.\par
\textbf{Complete:} submit if complete and verified, otherwise continue.
\end{minipage}}
\par\medskip
\fbox{\begin{minipage}[t]{0.455\linewidth}
\small\raggedright
\textbf{GEPA}\par\smallskip
\textbf{Input:} harness JSON and development feedback.\par
\textbf{Instruction:} reflect and revise under the shared interface and cost objective.\par
\textbf{Output:} complete three-artifact JSON.
\end{minipage}}\hfill
\fbox{\begin{minipage}[t]{0.455\linewidth}
\small\raggedright
\textbf{Meta-Harness}\par\smallskip
\textbf{Input:} searchable development archive.\par
\textbf{Instruction:} inspect history, choose a parent, write and validate a candidate.\par
\textbf{Output:} candidate files and hypothesis.
\end{minipage}}
\caption{Prompt templates for Original and the five adapted baselines. Runtime methods change context or stopping behavior. GEPA and Meta-Harness propose harness revisions before evaluation.}
\label{fig:baseline_prompts}

\end{figure*}

\begingroup
\subsection{API Pricing and Accounting}
\label{app:api_pricing}

Table~\ref{tab:api_accounting_rates} records the accounting configuration inspected on August 5, 2026. Rates use dollars per million tokens and retain the manuscript's currency normalization.

\begin{table}[!t]
\centering
\small
\resizebox{\linewidth}{!}{\begin{tabular}{@{}lrrr@{}}
\toprule
\rowcolor{evoGroup}
Model / accounting basis & Uncached input & Cached input & Output \\
\midrule
DeepSeek-V4-Flash & 0.14  & 0.0028 & 0.28  \\
GPT-5.6-Terra     & 2.00  & 0.20   & 12.00 \\
GPT-5.5           & 5.00  & 0.50   & 30.00 \\
\bottomrule
\end{tabular}}
\par

\caption{Configured accounting rates (\$/million tokens).}
\label{tab:api_accounting_rates}
\end{table}

If reported input usage includes cache hits, we first compute
\begin{equation}
\begin{gathered}
n_{\mathrm{uncached}}=n_{\mathrm{input}}-n_{\mathrm{cached}},\\
c=\frac{p_u n_{\mathrm{uncached}}+p_c n_{\mathrm{cached}}+p_o n_{\mathrm{output}}}{10^6}.
\end{gathered}
\end{equation}
Here $p_u$, $p_c$, and $p_o$ are the rates in Table~\ref{tab:api_accounting_rates}. Cached tokens incur no uncached-input charge.

\endgroup

\section{Cost and Performance Analysis}
\label{app:cost_analysis}

\subsection{Inference Cost and Performance Trade-offs}
\label{app:cost_performance}

\begin{figure*}[!t]
    \centering
    \includegraphics[width=\linewidth]{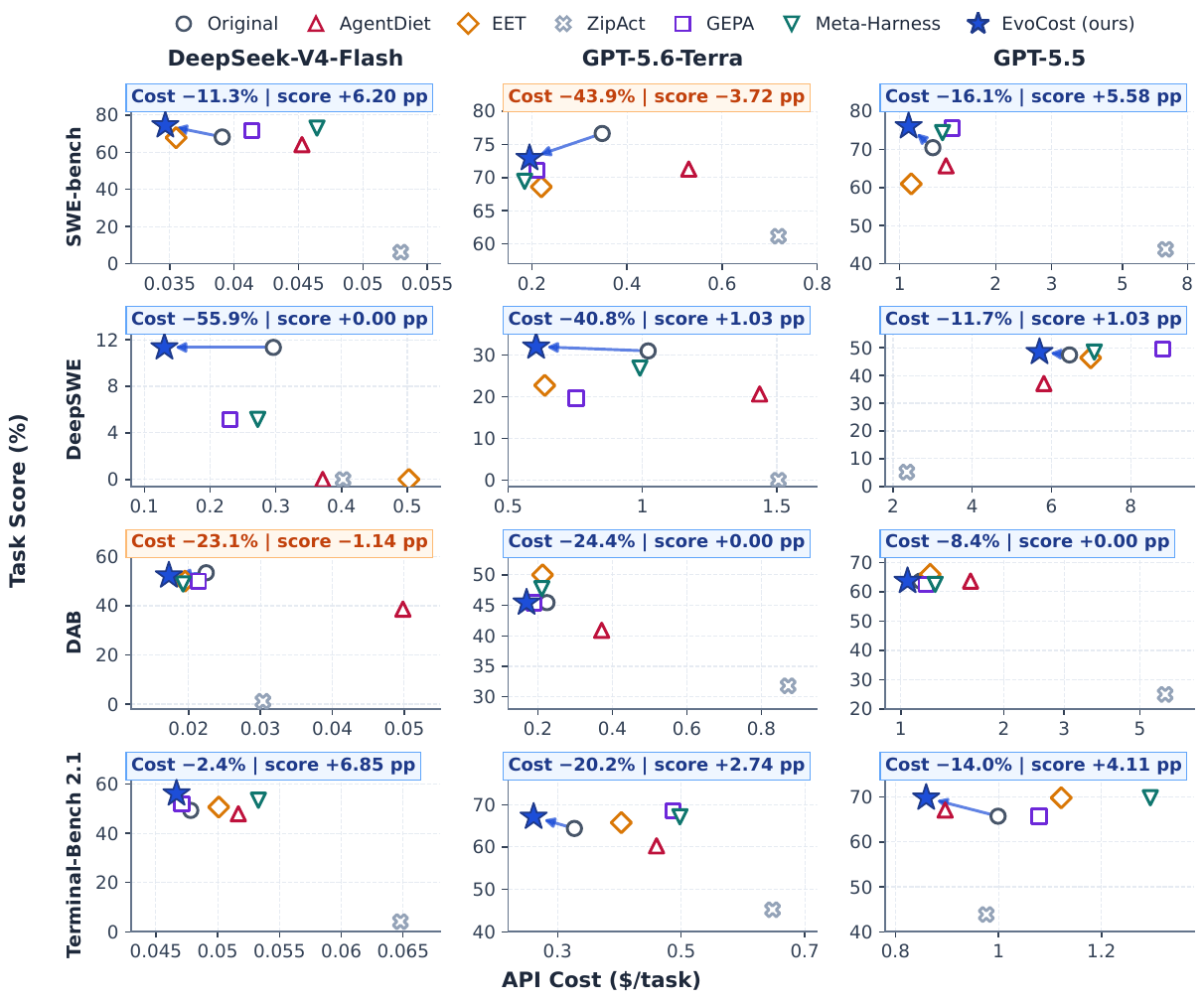}
    \par
    \caption{Inference cost and performance trade-offs across four benchmarks (rows) and three backbones (columns). Horizontal axes show inference cost (\$/task), and vertical axes show score (\%). Cost axes are logarithmic for GPT-5.5 on SWE-bench and DAB. Arrows connect Original to \sys, with annotations showing relative cost changes and score differences in percentage points.}
    \label{fig:cost_performance}
    
\end{figure*}

Figure~\ref{fig:cost_performance} plots the cost and score of all seven methods in Table~\ref{tab:main_results} for each benchmark and backbone. Positions toward the upper left indicate lower cost and higher performance.

\sys reduces cost relative to Original in all settings. On SWE-bench with GPT-5.6-Terra and DAB with DeepSeek-V4-Flash, these savings come with a modest score trade-off, whereas ZipAct on DeepSWE with GPT-5.5 illustrates a much steeper performance drop for lower cost.

\begingroup
\subsection{Evolution Cost and Break-even Analysis}
\label{app:evolution_cost}

For a harness-evolution method $m$, let $E_m$ denote the total API expenditure from the initial development rollouts through final harness selection. For \sys, this includes dependency annotation, patch generation, semantic judging, merging, installed-harness checks, and development-set validation. Rejected proposals and unsuccessful validation attempts remain included. For GEPA and Meta-Harness, the corresponding total includes reflection or proposer calls and all candidate evaluations. Each call is counted once, and final held-out evaluation is excluded from $E_m$.
\endgroup

\paragraph{Search expenditure.}
The methods share the same search budget limits, while their actual expenditure may differ because their search procedures differ.
Table~\ref{tab:search_accounting} reports total evolution API expenditure with GPT-5.6-Terra across four benchmarks. \sys incurs the lowest search cost on DeepSWE, but not on the other three benchmarks. Compared with Meta-Harness, its search cost is lower on three benchmarks and higher on SWE-bench. These results show that the inference cost savings do not require uniformly lower search expenditure. Their economic benefit instead depends on how many subsequent task queries share the evolved harness.

\begin{table*}[!t]

\centering
\small
\setlength{\tabcolsep}{4pt}
\resizebox{\linewidth}{!}{%
\begin{tabular}{lrrrrrrrr}
\toprule
\multirow{2}{*}{Method} & \multicolumn{2}{c}{SWE-bench} & \multicolumn{2}{c}{DeepSWE} & \multicolumn{2}{c}{DAB} & \multicolumn{2}{c}{TB-2.1} \\
\cmidrule(lr){2-3}\cmidrule(lr){4-5}\cmidrule(lr){6-7}\cmidrule(lr){8-9}
& Cost & \# Recover & Cost & \# Recover & Cost & \# Recover & Cost & \# Recover \\
\midrule
GEPA & 20.8481 & 152 & 99.4698 & 371 & 11.3786 & 328 & 25.2248 & $\infty$ \\
Meta-Harness & 22.2606 & 137 & 106.2578 & 3,496 & 23.1459 & 1,666 & 55.1580 & $\infty$ \\
\rowcolor{evoRow}
\sys & 34.8154 & 228 & 79.9158 & \textbf{192} & 16.6607 & \textbf{305} & 27.0458 & \textbf{411} \\
\bottomrule
\end{tabular}}
\par\smallskip
\parbox{\linewidth}{\footnotesize{Cost denotes total evolution API expenditure in \$. \# Recover counts task queries needed to offset this expenditure relative to Original, computed from mean inference costs in Table~\ref{tab:main_results} using Equation~\ref{app:eq:amortization}. $\infty$ denotes no finite recovery workload because inference cost does not decrease.}}

\caption{Evolution cost and recovery workload with GPT-5.6-Terra.}
\label{tab:search_accounting}
\end{table*}

\begin{figure*}[!t]
\centering
\includegraphics[width=0.8\linewidth]{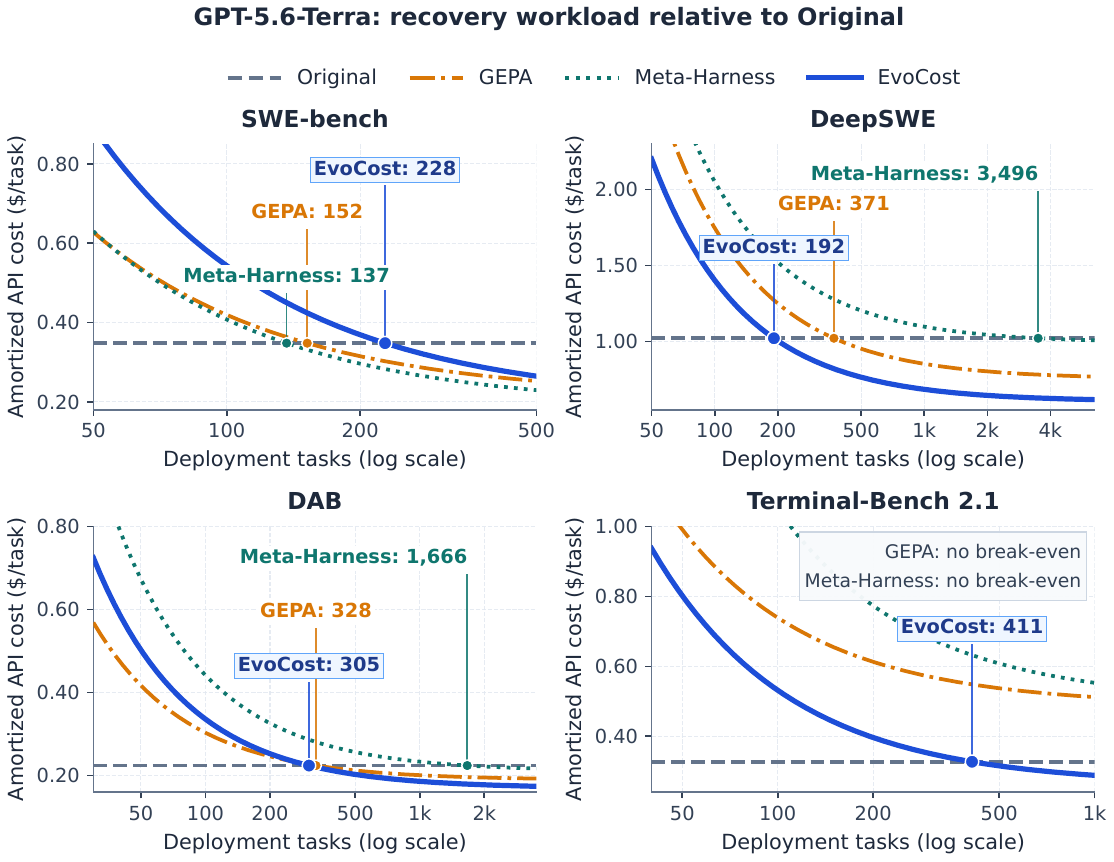}
\caption{{Amortized API cost with GPT-5.6-Terra, including evolution expenditure. Labels mark the workloads needed to recover search cost relative to Original.}}
\label{fig:amortized_cost}
\end{figure*}
{Figure~\ref{fig:amortized_cost} plots $E/N+C_1$ for each evolved harness and $C_0$ for Original. \sys reaches break-even after 192 to 411 deployment tasks.}

\paragraph{Amortization criterion.}
Let $E$ be the complete search API cost and let $C_0$ and $C_1$ be mean inference costs measured on the same evaluation tasks before and after evolution.
For a deployment workload of $N$ comparable tasks, the API-cost difference is
\begin{equation}
\Delta C_{\mathrm{total}}(N)=E+N(C_1-C_0).
\end{equation}
If $C_1<C_0$, the smallest workload with non-positive incremental API cost is
\begin{equation}
N_{\mathrm{break\text{-}even}}
=\left\lceil\frac{E}{C_0-C_1}\right\rceil.
\label{app:eq:amortization}
\end{equation}
There is no finite break-even workload when inference cost does not decrease and search incurs positive cost.
This calculation excludes hardware and labor costs and assumes the measured task distribution remains representative.
It must be accompanied by the score difference, since a cheaper but less capable harness need not be preferable.
Using the GPT-5.6-Terra inference costs in Table~\ref{tab:main_results}, \sys saves \$0.1529 per task on SWE-bench, \$0.4168 on DeepSWE, \$0.0548 on DAB, and \$0.0659 on TB-2.1. Equation~\ref{app:eq:amortization} therefore gives recovery workloads of 228, 192, 305, and 411 task queries, respectively. Each query denotes a complete benchmark task request rather than an individual model call. These estimates use the reported mean inference costs and assume comparable future tasks. Cost recovery does not imply unchanged task performance. Relative to Original, the reported \sys score decreases by 3.72 percentage points on SWE-bench and is preserved or improved on the other three benchmarks.
GEPA and Meta-Harness recover their evolution expenditure on SWE-bench, DeepSWE, and DAB, but not on TB-2.1, where their inference costs exceed Original. \sys reaches recovery sooner than either baseline on DeepSWE and DAB, whereas both baselines recover sooner on SWE-bench.

\paragraph{Comparing evolution methods.}
For two evolved harnesses $a$ and $b$, total API expenditure at workload $N$ is $E_a+NC_a$ and $E_b+NC_b$. If $C_a<C_b$, the smallest nonnegative workload at which $a$ is no more expensive is
\begin{equation}
N_{a\preceq b}=\max\!\left(0,\left\lceil\frac{E_a-E_b}{C_b-C_a}\right\rceil\right).
\end{equation}
{Tables~\ref{tab:search_accounting} and~\ref{tab:main_results} provide the search and inference costs for this comparison with GPT-5.6-Terra. \sys has lower inference cost than both evolution baselines on DeepSWE, DAB, and TB-2.1, so any initial search cost disadvantage decreases as deployment volume grows. On SWE-bench, Meta-Harness incurs lower search and inference costs than \sys, whereas \sys achieves a higher task score.}

\subsection{Inference Cost Decomposition}
\label{app:deployment_cost_decomposition}

\begin{figure*}[!t]

\centering
\includegraphics[width=\linewidth]{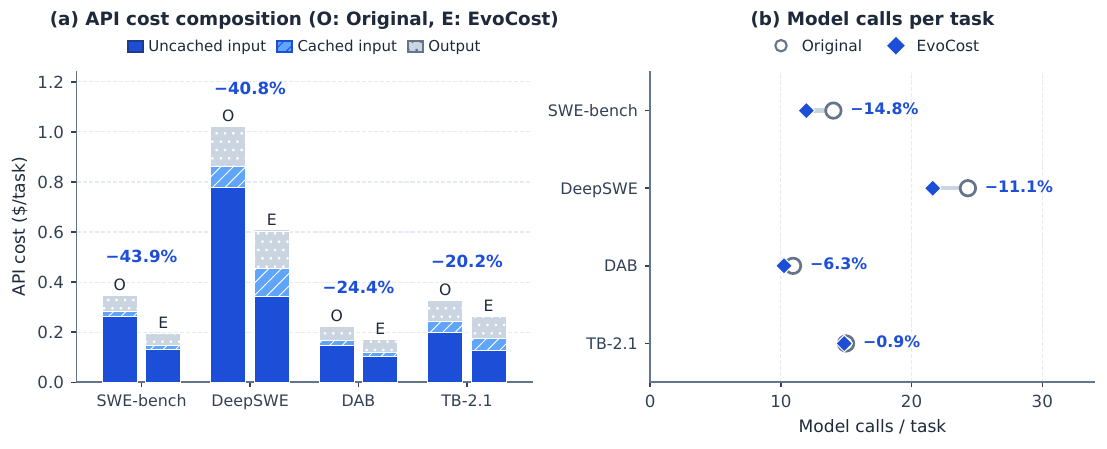}
\par
\caption{{Inference cost decomposition from GPT-5.6-Terra runs. (a) Mean token charges per task. (b) Mean model calls per task. Blue labels show relative changes from Original to \sys.}}
\label{fig:deployment_cost_decomposition}

\end{figure*}

Figure~\ref{fig:deployment_cost_decomposition} compares the Original and \sys harnesses with GPT-5.6-Terra, decomposing mean inference cost into uncached-input, cached-input, and output charges. {Token-charge shares and model-call counts come from the recorded Terra runs.} The accompanying model-call counts distinguish changes in interaction frequency from changes in token expenditure.

The cost reduction exceeds the reduction in call count on every benchmark. On SWE-bench, mean cost falls from \$0.3479 to \$0.1950 (43.9\%), while calls decrease by 14.8\%. The corresponding reductions are 40.8\% versus 11.1\% on DeepSWE, 24.4\% versus 6.3\% on DAB, and 20.2\% versus 0.9\% on TB-2.1. Thus, fewer calls alone do not account for the savings: average expenditure per call also decreases. Uncached-input charges contribute the largest absolute reduction on all four benchmarks. On TB-2.1, these savings offset increases in cached-input and output charges despite an almost unchanged call count. This decomposition is consistent with {cost-effective harness self-evolution} changing the token expenditure of execution, rather than merely shortening it.

\paragraph{{Case analysis: Sphinx signature rendering.}}
\label{app:sphinx_case}
{We compare Original and \sys on \texttt{sphinx-doc\_\_sphinx-7757} using the same GPT-5.6-Terra snapshot and API prices. Both runs resolve the issue. The evolved harness uses bounded repository queries, batches code and test edits, and switches to direct function checks after encountering missing test dependencies. These changes shorten search outputs and repeated installation logs.}
\begin{table}[!t]
\centering
\small
\resizebox{\linewidth}{!}{\begin{tabular}{lrr}
\toprule
\rowcolor{evoGroup}
Measurement & Original & \sys \\
\midrule
Model calls, including submission & 13 & \textbf{11} \\
Tool calls & 17 & 19 \\
Total input tokens & 240,053 & \textbf{144,364} \\
Uncached input tokens & 122,272 & \textbf{51,180} \\
Cached input tokens & 117,781 & 93,184 \\
Output tokens & 4,480 & 4,961 \\
\rowcolor{evoRow}
Rollout API cost (USD) & 0.3218602 & \textbf{0.1805288} \\
Resolved by the benchmark evaluator & Yes & Yes \\
\bottomrule
\end{tabular}}

\caption{Execution records for the Sphinx case.}
\label{tab:sphinx_case}
\end{table}
{Table~\ref{tab:sphinx_case} shows a 43.91\% cost reduction, mainly from uncached-input charges falling from \$0.2445 to \$0.1024. The 19 tool calls fit into 11 model calls because a response can invoke multiple tools. The \href{https://anonymous.4open.science/r/EvoCost-AnnoRepo/case/before_optimization.json}{original trajectory} and \href{https://anonymous.4open.science/r/EvoCost-AnnoRepo/case/after_optimization.json}{evolved trajectory} provide the per-call usage and execution records.}

\begin{figure*}[!t]
\centering
\begin{minipage}[t]{0.48\linewidth}
\centering
\includegraphics[width=\linewidth]{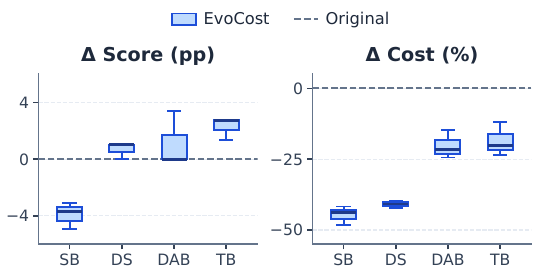}
\par
{\small (a) Fixed evolution cases}
\end{minipage}\hfill
\begin{minipage}[t]{0.48\linewidth}
\centering
\includegraphics[width=\linewidth]{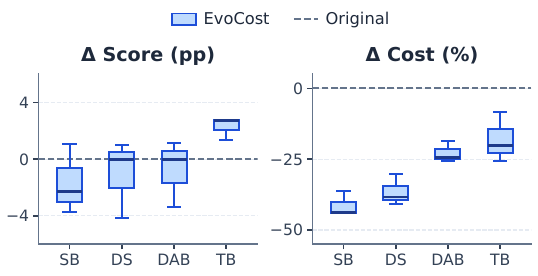}
\par
{\small (b) Different evolution cases}
\end{minipage}
\par\vspace{2pt}
\begin{minipage}[t]{0.48\linewidth}
\centering
\includegraphics[width=\linewidth]{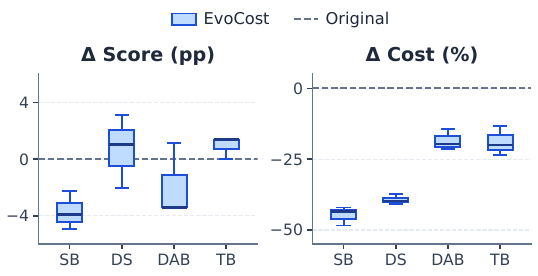}
\par
{\small (c) 8 tasks per stage}
\end{minipage}\hfill
\begin{minipage}[t]{0.48\linewidth}
\centering
\includegraphics[width=\linewidth]{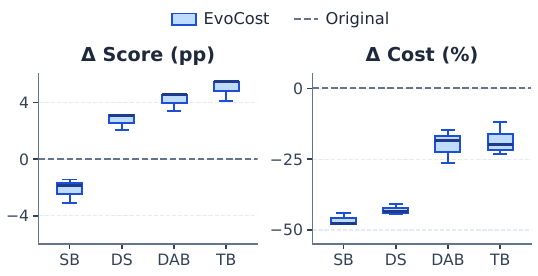}
\par
{\small (d) 16 tasks per stage}
\end{minipage}
\caption{\textbf{\sys consistently lowers inference cost across random seeds, development task samples, and disjoint discovery/validation splits with GPT-5.6-Terra.} Each panel summarizes three runs relative to Original on matched axes.}
\label{fig:evolution_seed_stability}
\label{fig:evolution_case_stability}
\end{figure*}

\section{Mechanism Analysis and Case Studies}
\label{app:mechanism_analysis}

\subsection{{Harness Modification Distribution}}
\label{app:harness_modification_distribution}

\begin{figure*}[!t]

\centering
\includegraphics[width=0.5\linewidth]{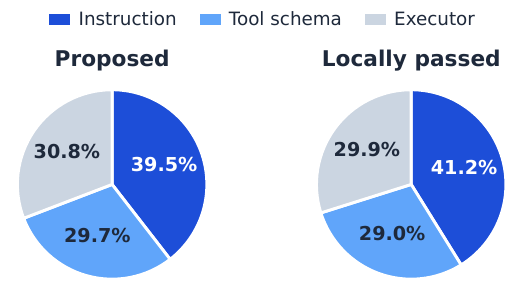}
\par
\caption{{Distribution of harness file modifications before and after patch screening. Each modified file counts once. Proposals can span multiple categories.}}
\label{fig:harness_modification_distribution}

\end{figure*}

{Figure~\ref{fig:harness_modification_distribution} summarizes 1,346 nonempty proposals and 1,170 proposals that pass the local patch gate. Instructions account for the largest share at both stages, while tool schemas and executors together account for the majority of modification events. This distribution shows that the search extends beyond instruction editing. These frequencies describe proposed and screened edits rather than each component's independent cost contribution.}

{The similar distributions are consistent with screening proposal quality rather than component type. The gate assesses validity, reusability, evidence support, and potential savings without explicitly favoring a component. Proposals can modify several components, whose counts change together when retained or rejected. Among proposals modifying instructions, tool schemas, and executors, the local pass rates are 93.00\%, 87.17\%, and 86.48\%, respectively. Each rate divides local passes by nonempty proposals for that component.}

\subsection{Evolution Cases and Failure Analysis}
\label{app:evolution_cases}

The following cases come from the four-cycle Terra runs.
They illustrate accepted mechanisms, integration failures, and local score and cost trade-offs.

\paragraph{Coordinated batch editing on SWE-bench.}
In cycle two, Parallel Patch Generation yields complementary instruction and tool changes from separate evidence batches.
For example, dependency analysis flags three operations outside the final action's dependency closure in a Sphinx trajectory. That accepted batch changes instructions only.
A separate accepted batch uses two Pylint trajectories containing recurring Python operations and failure-to-pivot segments to propose a batch-edit interface.
One cost hotspot comprises five Python operations with 13,587 observation characters.
The merged harness combines behavioral instructions with the new \texttt{apply\_edits} tool.
Its schema and executor accept caller-supplied exact replacements, preflight the batch, and return a bounded unified diff.
This enables coordinated edit requests without repository-specific answers.

Static checks were insufficient to establish that the tool worked.
The first installed-harness validation rejected a schema-valid two-edit request because the executor reported unexpected parameters.
After merger feedback and repair, validation successfully edited two tracked files, checked rollback on an invalid batch, rejected path traversal, and verified bounded diff output.
The repaired cycle retained the development score at 62.50\% and reduced mean inference cost from \$0.3248 to \$0.2580, a 20.59\% reduction.
All 16 development tasks were in the error-free cost comparison.
This case illustrates why interface consistency must be tested after integration, even when the source files parse correctly.

\paragraph{Instruction-only consolidation on DeepSWE.}
The evidence contains successful sibling operations with identical direct dependencies and failed attempts followed by a successful pivot.
The accepted harness retains an empty additional-tool registry and changes behavioral instructions.
It directs the agent to batch known independent probes, avoid singleton search/read loops, pivot when repeated failures add no evidence, and use targeted verification.
The cycle retains a 25.00\% development score while reducing mean cost from \$0.6483 to \$0.5187, a 20.00\% reduction over the same 16 error-free tasks.
A new tool is therefore not necessary for every accepted optimization.

\paragraph{Rejections and tolerated losses.}
Patch screening rejects a SWE-bench context tool whose schema permits empty query strings while its executor rejects them.
A separate proposal is rejected for allowing symlink reads outside the repository and exceeding its advertised output bound.
At the iteration level, the first SWE-bench cycle preserves score but produces no cost reduction, so the candidate is rolled back.

Not all accepted updates preserve development score exactly.
In DAB's fourth cycle, cost falls from \$0.1132 to \$0.0887, a 21.63\% reduction, while the score falls from 56.25\% to 50.00\%.
This example makes the local trade-off explicit: passing Hybrid Gating is not a guarantee of unchanged performance, even before held-out evaluation.

\begin{table*}[!t]

\centering
\small
\setlength{\tabcolsep}{4pt}
\begin{tabular}{llrrl}
\toprule
\rowcolor{evoGroup}
Benchmark & Cycle & Score (\%) & Cost & Decision \\
\midrule
SWE-bench & 1 & $62.50\to62.50$ & $0.2916\to0.2916$ & \textcolor{evoMuted}{Roll back} \\
\rowcolor{evoRow}
SWE-bench & 2 & $62.50\to62.50$ & $0.3248\to0.2580$ & \textcolor{evoBlue}{\textbf{Accept}} \\
\rowcolor{evoRow}
DeepSWE & 1 & $25.00\to25.00$ & $0.6483\to0.5187$ & \textcolor{evoBlue}{\textbf{Accept}} \\
\rowcolor{evoRow}
DAB & 4 & $56.25\to50.00$ & $0.1132\to0.0887$ & \textcolor{evoBlue}{\textbf{Accept}} \\
\bottomrule
\end{tabular}

\caption{Within-cycle development comparisons for the recorded Terra cases. Arrows show reference to candidate. Costs are in \$/task.}
\label{tab:evolution_case_outcomes}
\end{table*}

\subsection{Useful Evidence Within a Broad Search}
\label{app:typed_label_case}

This case illustrates why cost and structured trajectory annotations alone can be insufficient for safe harness optimization.
A broad interaction may contain substantial irrelevant output alongside evidence needed for downstream decisions.
Without dependency information, a cost-directed optimizer can identify such an interaction as an expensive hotspot, but cannot distinguish the useful evidence from the dispensable exploration.
This risks aggressive harness edits that suppress reasonable exploration rather than narrowing unnecessary work.
Dependency-aware evidence addresses this ambiguity by linking the information produced during exploration to its downstream use.
The case is DeepSWE task \path{datacurve/prometheus-typed-label-sorting} in \texttt{prometheus/prometheus}.

\paragraph{Task and localization.}
The task requires a stable total order for labels containing numbers, durations, byte sizes, semantic versions, IP addresses, CIDR ranges, timestamps, and ordinary strings. It also requires precise comparison of large values, ties broken by the original strings, and separate treatment of leading whitespace. The existing \texttt{sort\_by\_label} and \texttt{sort\_by\_label\_desc} functions rely on \texttt{natsort.Compare}, which does not implement these requirements. The task supplies no error file or stack trace. The agent discovers the relevant functions in \texttt{promql/functions.go} during execution.

\begin{figure*}[!t]

\centering
{\color{black}\includegraphics[width=0.8\linewidth]{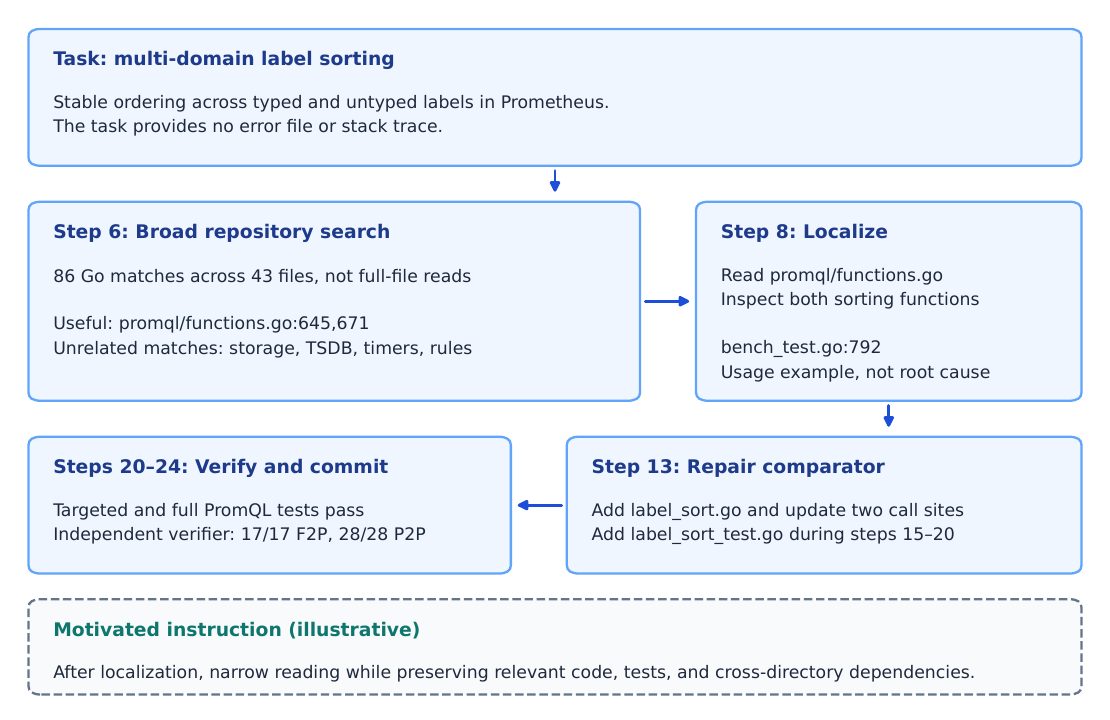}}
\par
\caption{{Why cost hotspots alone can lead to over-pruning.}
}
\label{fig:typed_label_case}

\end{figure*}

\paragraph{Observed interaction sequence.}
Figure~\ref{fig:typed_label_case} summarizes the run. Step 5 searches repository-wide for natural ordering, labels, semantic versions, durations, and CIDR, and prints \texttt{go.mod}. Its output is truncated. Step 6 repeats the comparator search, returning 86 Go code matches across 43 files. Each match contains a code snippet. The search below is one subcommand of this interaction, alongside directory listing and dependency-name searches.
\begin{quote}\footnotesize\ttfamily\raggedright
grep -RInE 'Natural|natural|\allowbreak Compare.*[Ll]abel|\allowbreak [Ll]abel.*Compare|SortFunc'\newline
--include='*.go' . 2>/dev/null | head -300
\end{quote}

Step 7 explores \texttt{web/ui}, returning 33 matches across 11 TS and TSX files. Although this explores the wrong implementation module, function documentation provides a useful clue leading back to PromQL. Step 8 reads lines 600\rangesep{}720 of \texttt{promql/functions.go} and finds a usage example at \texttt{promql/bench\_test.go:792}. Steps 9\rangesep{}11 inspect \texttt{natsort}, dependencies, and existing PromQL tests. Step 13 introduces \texttt{promql/label\_sort.go} and changes both sorting call sites. Steps 15\rangesep{}20 add tests and resolve a compilation timeout and a test-expectation correction before targeted testing succeeds. Steps 21\rangesep{}22 run the full PromQL tests successfully, and step 24 commits the three changed files.

\paragraph{Mixed evidence in one interaction.}
The step-6 output includes these abbreviated matches. Paths and line numbers are retained, with ellipses marking omissions.
\begin{quote}\small\ttfamily\raggedright
./storage/remote/\allowbreak{}read\_handler.go:97: slices.SortFunc(\allowbreak{}sortedExternalLabels, ...)\par
./tsdb/wlog/checkpoint.go:441: slices.SortFunc(refs, ...)\par
./tsdb/db.go:752: slices.SortFunc(loadable, ...)\par
./util/stats/timer.go:87: slices.SortFunc(timers, ...)\par
./rules/manager.go:425: slices.SortFunc(rgs, ...)\par
./promql/functions.go:645: slices.SortFunc(vectorVals[0], ...)\par
./promql/functions.go:671: slices.SortFunc(vectorVals[0], ...)
\end{quote}
The final two matches point to the sorting functions subsequently inspected and modified. Lines 642\rangesep{}688 contain the relevant implementation, and the example at \texttt{promql/bench\_test.go:792} shows \texttt{sort\_by\_label(metric, "foo", "bar")}. This example supplies usage context rather than the root cause.

The other displayed matches concern external-label ordering in remote reads, checkpoint references, database blocks, timer creation order, and rule groups. Additional unrelated matches concern WAL segments at \texttt{tsdb/wlog/wlog.go:906}, database blocks at \texttt{tsdb/db.go:1864,1946}, compaction inputs at \texttt{tsdb/compact.go:284,474}, and rule ordering at \texttt{rules/group.go:331}. Azure target sorting at \texttt{discovery/azure/azure\_test.go:862} and exemplar sorting at \texttt{scrape/scrape.go:1803} and \texttt{scrape/scrape\_append\_v2.go:285} likewise do not implement the label comparator being repaired.

The step-7 match at \path{web/ui/react-app/src/pages/flags/Flags.tsx:30} sorts UI flag strings. However, \path{web/ui/mantine-ui/src/promql/functionDocs.tsx} provides useful cross-directory documentation, explicitly acknowledged in the agent's step-8 reasoning. The \texttt{go.mod} file, \texttt{natsort} package, and PromQL tests also provide dependency and verification context. These distinctions follow the matched code's role and its subsequent use, not simply whether the final patch changes that file.
This distinction is precisely what structured annotations without dependency information cannot represent: they can expose that the interaction is broad and expensive, but not which parts of its output later support localization, repair, or verification.
Consequently, treating the interaction only as a cost hotspot can encourage an overly broad pruning rule, even though part of the exploration is useful.
Dependency analysis instead provides evidence for a more selective intervention: preserve information that supports downstream decisions while reducing unrelated or repeated exploration.
We do not claim that every StrucAno run would remove this interaction, since no counterfactual rerun removes each match to test its necessity.

\paragraph{Repair and verification.}
The patch modifies \texttt{promql/functions.go} and adds \texttt{promql/label\_sort.go} and \texttt{promql/label\_sort\_test.go}. The new comparator classifies values, compares within each type, and breaks ties using the original strings. It uses \texttt{math/big.Rat} for numbers, durations, and byte sizes. The ascending call replaces the previous conditional on \texttt{natsort.Compare(lv1, lv2)} with \texttt{return compareLabelValues(lv1, lv2)}. The descending call uses the negated comparator.

At step 20, \texttt{go test ./promql -run '\^{}TestCompareLabelValues' -count=1} passes in 0.062 seconds. The full \texttt{go test ./promql} run at steps 21\rangesep{}22 returns exit code zero in 21.571 seconds. Independent verification reports reward one, with 17 of 17 fail-to-pass tests and 28 of 28 pass-to-pass tests passing. The merged test report contains 45 tests, all passed.

\begin{figure*}[!t]
\centering
\includegraphics[width=\linewidth]{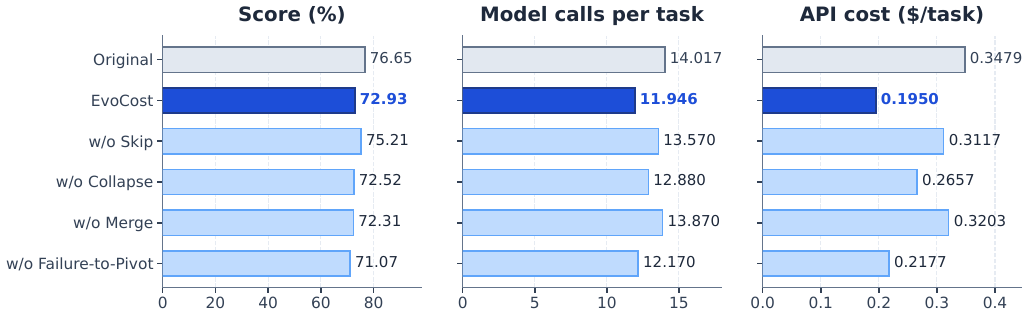}
\par
\caption{SWE-bench ablations with GPT-5.6-Terra, disabling one pattern per evolution run.}
\label{fig:intervention_ablation}
\end{figure*}

\begin{figure*}[!t]
\centering
\includegraphics[width=\linewidth]{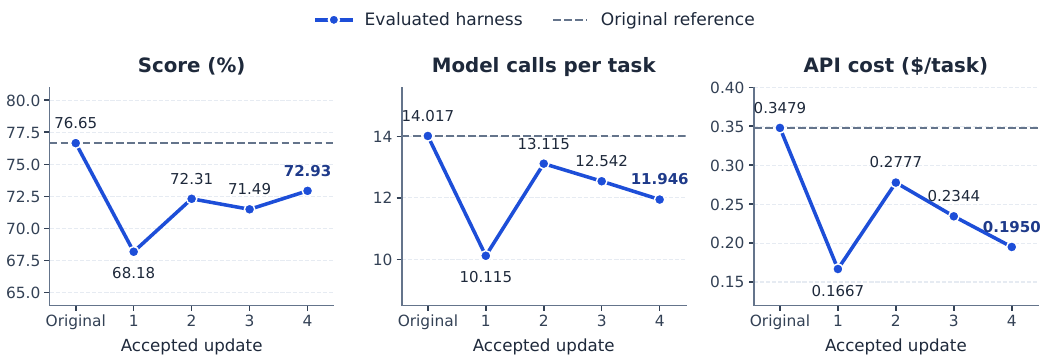}
\par
\caption{Held-out SWE-bench results after each accepted update with GPT-5.6-Terra. Dashed lines mark Original. Updates follow acceptance order. Calls and costs are per task.}
\label{fig:accepted_updates}
\end{figure*}

\paragraph{Implication for harness edits.}
This case exposes a limitation of dependency-agnostic cost optimization.
A StrucAno-style representation can identify step 6 as an expensive broad search from its operation type, resources, outcome summary, and cost, but has no structural signal that some returned PromQL locations are consumed by later localization and repair.
An optimizer using this evidence alone can overgeneralize the cost hotspot into a rule discouraging repository-wide exploration.

The dependency-aware representation supports a different intervention.
It distinguishes exploration whose outputs support downstream decisions from exploration that does not.
For this trajectory, optimization should retain initial localization and narrow subsequent inspection once the relevant implementation is identified.
This motivates the candidate instruction below.
\begin{quote}
After locating the relevant implementation, focus further reading on that file and directly related code and tests. Follow dependencies outside the directory when needed, make the minimal repair, and run targeted tests.
\end{quote}

The resulting distinction is between \emph{avoiding exploration} and \emph{avoiding unnecessary exploration}.
Cost and structured annotations alone reveal that an interaction is expensive; dependency information provides evidence about which information produced by that interaction must be preserved.
This case therefore illustrates why dependency-aware evidence can support more targeted harness edits than cost-aware structured annotations alone.

\subsection{Intervention Ablations}
\label{app:intervention_ablation}
\begingroup
We disable Skip, Collapse, Merge, and Failure-to-Pivot separately during evolution while fixing the initial harness, development tasks, and search budgets. Figure~\ref{fig:intervention_ablation} reports held-out SWE-bench results with GPT-5.6-Terra, with model calls and API costs averaged per task.

\begin{table*}[!t]
\centering
\caption{\textbf{\sys remains robust under 10\% random DAG edge perturbations with GPT-5.6-Terra.} Cost still drops by 17.85\%--42.09\% relative to Original while scores stay within 1.37 points of unperturbed runs. Scores are in \% and costs in \$/task.}
\label{tab:dag_perturbation}
\vskip 0.05in
\small
\setlength{\tabcolsep}{4pt}
\renewcommand{\arraystretch}{1.06}
\resizebox{0.65\linewidth}{!}{%
\begin{tabular}{lrrrrrrrr}
\toprule
\multirow{2}{*}{Method} & \multicolumn{2}{c}{SWE-bench} & \multicolumn{2}{c}{DeepSWE} & \multicolumn{2}{c}{DAB} & \multicolumn{2}{c}{TB-2.1} \\
\cmidrule(lr){2-3}\cmidrule(lr){4-5}\cmidrule(lr){6-7}\cmidrule(lr){8-9}
& Score $\uparrow$ & Cost $\downarrow$ & Score $\uparrow$ & Cost $\downarrow$ & Score $\uparrow$ & Cost $\downarrow$ & Score $\uparrow$ & Cost $\downarrow$ \\
\midrule
Original & 76.65 & 0.3479 & 30.93 & 1.0210 & 45.45 & 0.2243 & 64.38 & 0.3272 \\
\rowcolor{evoRow}
\sys & 72.93 & \textbf{0.1950} & \textbf{31.96} & 0.6042 & \textbf{45.45} & \textbf{0.1695} & \textbf{67.12} & \textbf{0.2613} \\
Corrupted DAG & 73.14 & 0.2027 & 30.93 & \textbf{0.5913} & 44.32 & 0.1767 & 65.75 & 0.2688 \\
\bottomrule
\end{tabular}}
\end{table*}

Disabling any pattern increases both model calls and API cost, with Merge and Skip contributing the largest cost savings. Notably, removing Collapse, Merge, or Failure-to-Pivot lowers task score alongside higher cost, confirming that these three structural patterns improve efficiency without sacrificing accuracy. In contrast, removing Skip raises the score from 72.93\% to 75.21\% while increasing cost from \$0.1950 to \$0.3117 per task, illustrating Skip's role as a high-leverage accuracy and cost trade-off regulated by Hybrid Gating.
\endgroup

\subsection{Accepted Harness Updates}
\label{app:accepted_updates}
\begingroup
\paragraph{From candidate patches to accepted updates.}
Each cycle generates candidate patches independently from a shared harness snapshot. Patch-level screening checks validity, reusability, evidence support, and expected savings. Retained patches are merged into a candidate harness, which undergoes installed-harness checks and iteration-level validation on development tasks. Each accepted update represents one merged harness change that passes these checks. Across the four benchmarks, GPT-5.6-Terra produces 12 accepted updates, including four on SWE-bench.

\paragraph{Held-out evaluation.}
Figure~\ref{fig:accepted_updates} evaluates the harness after each accepted SWE-bench update on the full held-out set in acceptance order. Three of the four updates reduce both model calls and cost relative to the preceding harness, and all four remain cheaper than Original. This trajectory reflects the staged design of Hybrid Gating (Table~\ref{tab:gating_hyperparams}): the initial Explore stage ($p_1=0.87$) permits an aggressive cost reduction in Update 1 (\$0.3479 to \$0.1667) at a lower score (68.18\%), after which tighter retention thresholds guide Updates 2 through 4 to recover accuracy to 72.93\% while keeping model calls 14.8\% lower and cost 43.9\% lower than Original.
\endgroup

\section{Dependency Evidence Reliability Details}
\label{app:dag_quality}

\begingroup

\paragraph{Human audit.}
Two reviewers independently audited eight trajectories across all four benchmarks, covering 148 action steps. Initial disagreement was 8.41\%, with about 2.03\% remaining unresolved after joint review. In Table~\ref{tab:annotation_audit}, Type and State report operation-type and execution-status accuracy, Recall measures reachability over 194 reference dependencies, Complete measures full evidence retention across 136 dependent steps, and Edges counts predicted edges.
Across the three backbones, recall spans 84.5\% to 99.0\%, with GPT-5.5 reaching 99.0\% recall and 98.5\% completeness.

\paragraph{Controlled edge perturbations.}
To test robustness to annotation noise, we randomly add 10\% extra edges to the DAG (Corrupted DAG) and evaluate the evolved harnesses with GPT-5.6-Terra. As shown in Table~\ref{tab:dag_perturbation}, cost still drops by 17.85\% to 42.09\% relative to Original across all four benchmarks, while scores stay within 1.37 points of the unperturbed runs. Because the DAG only proposes candidates while Hybrid Gating validates the merged harness empirically, \sys remains resilient to moderate dependency noise.

\endgroup

\end{document}